\documentclass[letterpaper]{article} 
\usepackage{aaai2027}  
\usepackage[hyphens]{url}  
\usepackage{graphicx} 
\usepackage{natbib}  
\usepackage{caption} 
\usepackage{algorithm}
\usepackage{algorithmic}
 \usepackage{array}
\usepackage{newfloat}
\usepackage{listings}
\DeclareCaptionStyle{ruled}{labelfont=normalfont,labelsep=colon,strut=off} 
\floatstyle{ruled}
\newfloat{listing}{tb}{lst}{}
\floatname{listing}{Listing}

\usepackage{booktabs}

\usepackage{amssymb}

\title{OmniPathBench: A Comprehensive Benchmark for Pathology MLLMs Across Visual Modalities and Clinical Tasks}
\author{
}
\affiliations{
    \textsuperscript{\rm 1}Association for the Advancement of Artificial Intelligence\\

    1101 Pennsylvania Ave, NW Suite 300\\
    Washington, DC 20004 USA\\
    proceedings-questions@aaai.org
}

\author{
    Xinheng Lyu\textsuperscript{\rm 1,2,3},
    Wenting Chen\textsuperscript{\rm 4},
    Junjie Zhou\textsuperscript{\rm 5},
    Meidan Ding\textsuperscript{\rm 1},\\
    Le Lu\textsuperscript{\rm 5},
    Sen Yang\textsuperscript{\rm 5},
    Xiangjian He\textsuperscript{\rm 2}\corresponding,
    Linlin Shen\textsuperscript{\rm 1,6,7}\corresponding
}

\affiliations{
    \textsuperscript{\rm 1}Shenzhen University, Shenzhen, China\\
    \textsuperscript{\rm 2}University of Nottingham Ningbo China, Ningbo, China\\
    \textsuperscript{\rm 3}University of Nottingham, Nottingham, United Kingdom\\
    \textsuperscript{\rm 4}Stanford University, Stanford, CA, USA\\
    \textsuperscript{\rm 5}Independent Researcher\\
    \textsuperscript{\rm 6}Intelligent Computing Center, Shenzhen University\\
    \textsuperscript{\rm 7}Guangdong Key Laboratory of Intelligent Information Processing, Shenzhen University\\
    sean.he@nottingham.edu.cn, llshen@szu.edu.cn
}

\begin{document}

\maketitle

\begin{abstract}
Despite rapid progress in multimodal large language models (MLLMs), their capabilities across the diverse visual examinations and clinical tasks encountered in pathology remain insufficiently characterized. Existing pathology benchmarks often emphasize H\&E or report pooled results that obscure modality- and task-specific capabilities. We introduce OmniPathBench, a comprehensive multimodal pathology benchmark comprising 5,662 images and 8,386 open- and closed-ended image-grounded questions. It covers 11 pathology modalities organized into four visual-evidence groups and 15 tasks spanning Perception, Diagnosis, and Clinical Decision Support. To enable scalable construction with continuous quality control, we develop PathVQALoop, a feedback-driven agentic framework that automatically incorporates audit feedback to iteratively improve QA construction. Evaluation of 11 MLLMs and three medical agents shows that Gemini-3.1-Pro achieves the highest overall score of 58.20\%. Model rankings vary substantially across modalities and tasks, while all evaluated systems perform better on Perception than on Diagnosis. These findings demonstrate that H\&E-centered evaluation and pooled scores alone cannot adequately characterize the pathology capabilities of MLLMs.
\end{abstract}

\begin{table*}[t]
\centering
\small
\setlength{\tabcolsep}{2.0mm} 
\renewcommand{\arraystretch}{1.18}
\begin{tabular}{l|cccc|ccc|cc}
\hline\hline
\textbf{Benchmark} & \textbf{\# Mod.} & \textbf{\# Tasks} & \textbf{Mod.-wise} & \textbf{Task-wise} & \textbf{PE} & \textbf{DX} & \textbf{CDS} & \textbf{Images / QA} & \textbf{Expert QC} \\
\hline
PathVQA (2020) & 7\textsuperscript{*} & 6\textsuperscript{*} & $\times$ & $\times$ & $\circ$ & $\circ$ & $\times$ & 4,998 / 32,799 & $\times$ \\
Quilt-VQA (2024) & 4\textsuperscript{*} & 5\textsuperscript{*} & $\times$ & $\times$ & $\circ$ & $\circ$ & $\times$ & 985 / 1,283 & $\times$ \\
PathMMU (2024) & 4\textsuperscript{*} & 7\textsuperscript{*} & $\times$ & $\times$ & $\circ$ & $\circ$ & $\times$ & 24,067 / 33,428 & $\checkmark$ \\
PathQABench (2024) & 1 & 4 & $\times$ & $\checkmark$ & $\checkmark$ & $\checkmark$ & $\checkmark$ & 52 / 312 & $\checkmark$ \\
PBSBench (2026) & 1 & 4 & $\times$ & $\checkmark$ & $\checkmark$ & $\circ$ & $\times$ & 1,498 / 4,495 & $\checkmark$ \\
DALPHIN (2026) & 2 & 4 & $\times$ & $\checkmark$ & $\checkmark$ & $\checkmark$ & $\times$ & 1,236 / 1,681 & $\checkmark$ \\
\textbf{OmniPathBench} & \textbf{11} & \textbf{15} & $\checkmark$ & $\checkmark$ & $\checkmark$ & $\checkmark$ & $\checkmark$ & \textbf{5,662 / 8,386} & $\checkmark$ \\
\hline\hline
\end{tabular}
\caption{Comparison of representative image-level pathology VQA benchmarks by modality and task scope, reporting granularity, scale, and expert quality control. PE, DX, and CDS denote Perception, Diagnosis, and Clinical Decision Support; Mod.-wise and Task-wise indicate stratified reporting. $\checkmark$, $\circ$, and $\times$ denote explicit coverage or reporting, related but unstratified content, and no explicit coverage or reporting, respectively. \textsuperscript{*} marks counts estimated by our manual inspection when no explicit taxonomy is reported. Expert QC denotes reported expert involvement, not necessarily full-set item-level review.}
\label{tab:benchmark_comparison}
\end{table*}

\section{Introduction}
\label{sec:introduction}

Research on multimodal large language models (MLLMs) for pathology has expanded rapidly, progressing from the application of general-purpose models to medically adapted and pathology-specialized systems, and more recently to agentic frameworks~\cite{lu2024multimodal, xu2025lingshu,zhang2026pathoagenticrag,lyu2025wsi,li2026pathloop}. Along this trajectory, these systems have been explored as assistants for region-of-interest (ROI) interpretation. They can perceive tissue- and cell-level morphological features in pathology images, translate visual evidence into diagnostic and grading assessments, and integrate clinical information to support pathology-informed decisions~\cite{lu2024multimodal,seyfioglu2024quilt,zhang2026patho}. As these systems assume increasingly broad roles in pathology, it has become essential to delineate their capability boundaries and assess the reliability of their outputs across clinically relevant settings.

To evaluate these expanding capabilities, a growing body of pathology benchmarks has emerged. Large-scale benchmarks such as PathVQA~\cite{he2020pathvqa} and PathMMU~\cite{sun2024pathmmu} pursue broad coverage through scalable question construction and diverse image collections, whereas more focused benchmarks such as PathQABench~\cite{lu2024multimodal} and DALPHIN~\cite{lems2026dalphin} emphasize expert-curated questions and clinically focused evaluation within specific pathology settings. Together, these benchmarks have broadened the evaluation of pathology MLLMs and agents, yet important challenges remain in aligning current evaluation settings with the demands of real-world pathology practice.

The first major challenge is the limited coverage of pathology modalities. In clinical diagnostic workups, pathologists often draw on complementary evidence from multiple visual examinations, each emphasizing different diagnostic signals~\cite{shafi2023artificial,nagtegaal20192019}. Gross examination captures lesion extent and margins, routine histology resolves tissue architecture and cellular morphology, and specialized examinations reveal protein expression, ultrastructure, or spatial molecular alterations~\cite{wang2024pathology,niazi2019digital,ogino2016role}. Existing benchmarks, however, remain predominantly centered on H\&E; even when other examinations are included, pathology modality is not systematically treated as an explicit evaluation dimension with separately reported performance (Table~\ref{tab:benchmark_comparison}). Consequently, pooled results do not reveal how reliably MLLMs interpret the modality-specific evidence provided by different pathology examinations.

The second major challenge is the lack of a consistent, clinically grounded decomposition of pathology capabilities. Modality specifies the visual evidence presented to a model, but not the inferential endpoint that this evidence is intended to support. In practice, pathological evidence may be directly characterized, synthesized into a diagnostic assessment, or applied to a bounded downstream decision, with each endpoint imposing qualitatively different demands. Existing benchmarks frequently partition questions by linguistic form, answer format, or broad topic, thereby collapsing these levels of interpretation within a single evaluation. As a result, aggregate performance provides limited insight into model strengths and weaknesses across visual perception, diagnostic synthesis, and downstream clinical application.

\begin{figure*}[t]
\centering
\includegraphics[width=1\textwidth]{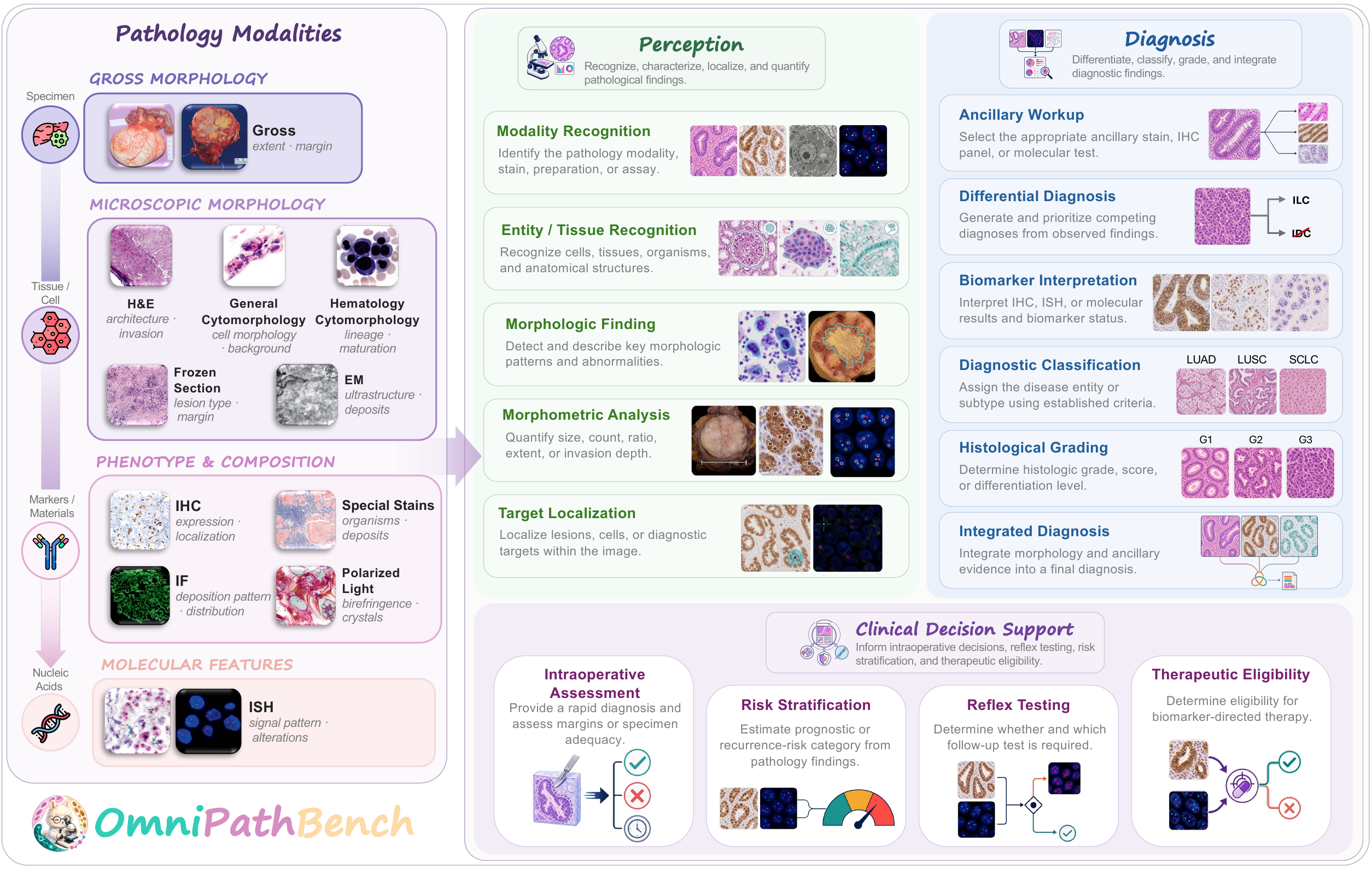} 
\caption{Overview of OmniPathBench. The benchmark covers 11 pathology imaging modalities, organized by their predominant visual evidence, and 15 tasks spanning Perception, Diagnosis, and Clinical Decision Support.}
\label{fig:benchmark_overview}
\end{figure*}

To address these challenges, we introduce \textbf{OmniPathBench}, a comprehensive ROI-level benchmark designed to evaluate MLLMs and medical agents across diverse pathology modalities and tasks, as illustrated in Figure~\ref{fig:benchmark_overview}. OmniPathBench comprises 5,662 images and 8,386 open- and closed-ended image-grounded questions. For modality coverage, it encompasses 11 pathology modalities organized according to their predominant visual evidence into four groups: \emph{Gross Morphology}, \emph{Microscopic Morphology}, \emph{Phenotype \& Composition}, and \emph{Molecular Features}. For task coverage, it defines 15 endpoint-oriented tasks spanning \emph{Perception}, \emph{Diagnosis}, and \emph{Clinical Decision Support}. Together, the two axes separate variation in the visual evidence presented from variation in the required interpretive endpoint, enabling systematic modality-wise and task-wise evaluation.

To support the construction of OmniPathBench at scale, we develop \textbf{PathVQALoop}, a feedback-driven agentic loop that extracts error patterns from automated and stratified human audits to refine subsequent construction rounds, supporting broad modality and task coverage with iterative quality improvement.

We benchmark 11 representative MLLMs and three medical agents across both open- and closed-ended questions, using two junior pathologists on a stratified 150-question subset as a human reference. The evaluation reveals substantial variation across pathology modalities and tasks: model rankings shift across categories, no system  maintains a uniform advantage, and performance is consistently stronger on \emph{Perception} than on \emph{Diagnosis}. These findings expose capability differences that are obscured by H\&E-centered evaluation and a single pooled score.

Our main contributions are summarized as follows:
\begin{itemize}
    \item We introduce \textbf{OmniPathBench}, comprising 5,662 images and 8,386 image-based questions with systematic coverage of 11 pathology modalities organized into four groups according to their predominant visual evidence.
    \item We establish 15 tasks across Perception, Diagnosis, and Clinical Decision Support, enabling fine-grained task-wise characterization complementary to modality-resolved evaluation.
    \item We develop \textbf{PathVQALoop}, a feedback-driven agentic framework for scalable pathology VQA construction that iteratively incorporates feedback from automated audits and stratified human and expert review.
\end{itemize}

\section{Related Work}
\label{sec:related_work}

\subsection{Pathology MLLMs}
Pathology MLLMs have progressed from domain-specific vision--language alignment toward interactive assistance and explicit diagnostic reasoning~\cite{sun2023pathasst,li2026pathmem}. PathChat combines a pathology-pretrained vision encoder with instruction tuning for open-ended dialogue~\cite{lu2024multimodal}, while Quilt-LLaVA derives localized visual supervision from educational histopathology videos~\cite{seyfioglu2024quilt}. Subsequent efforts expand the scale and reasoning depth of pathology supervision: PathGen-LLaVA scales image--text supervision through multi-agent generation~\cite{sun2025pathgen}, whereas Patho-R1 uses reinforcement learning to optimize pathology-oriented reasoning~\cite{zhang2026patho}. Together, these models demonstrate the potential of domain specialization for pathology description, question answering, and diagnosis. However, a unified benchmark that systematically evaluates these models across diverse pathology modalities and clinically distinct task levels remains lacking.

\subsection{Pathology VQA Benchmarks}
To evaluate the evolving capabilities of medical models, pathology VQA benchmarks have advanced in scale and professional validation. Pioneering datasets (PathVQA~\cite{he2020pathvqa}, Quilt-VQA~\cite{seyfioglu2024quilt}, PathMMU~\cite{sun2024pathmmu}) expanded evaluation scale using textbooks, educational videos, and expert reviews. However, they stratify performance primarily by linguistic question types or data sources, offering limited insight into specific diagnostic capabilities. More recent efforts introduce clinically structured evaluation but evaluate narrower pathology settings: PathQABench~\cite{lu2024multimodal} and DALPHIN~\cite{lems2026dalphin} are confined primarily to histomorphology, while PBSBench evaluates exclusively hematology cytomorphology~\cite{wang2026pbsbench}. Although the microscopy dataset $\mu$-Bench~\cite{lozano2024mu} encompasses multiple modalities, its tasks primarily target general biological analysis rather than clinical pathology diagnosis. As summarized in Table~\ref{tab:benchmark_comparison}, existing ROI-level pathology benchmarks fail to jointly provide broad modality coverage and a hierarchical evaluation across clinically distinct task levels.

\begin{figure*}[t]
\centering
\includegraphics[width=1\textwidth]{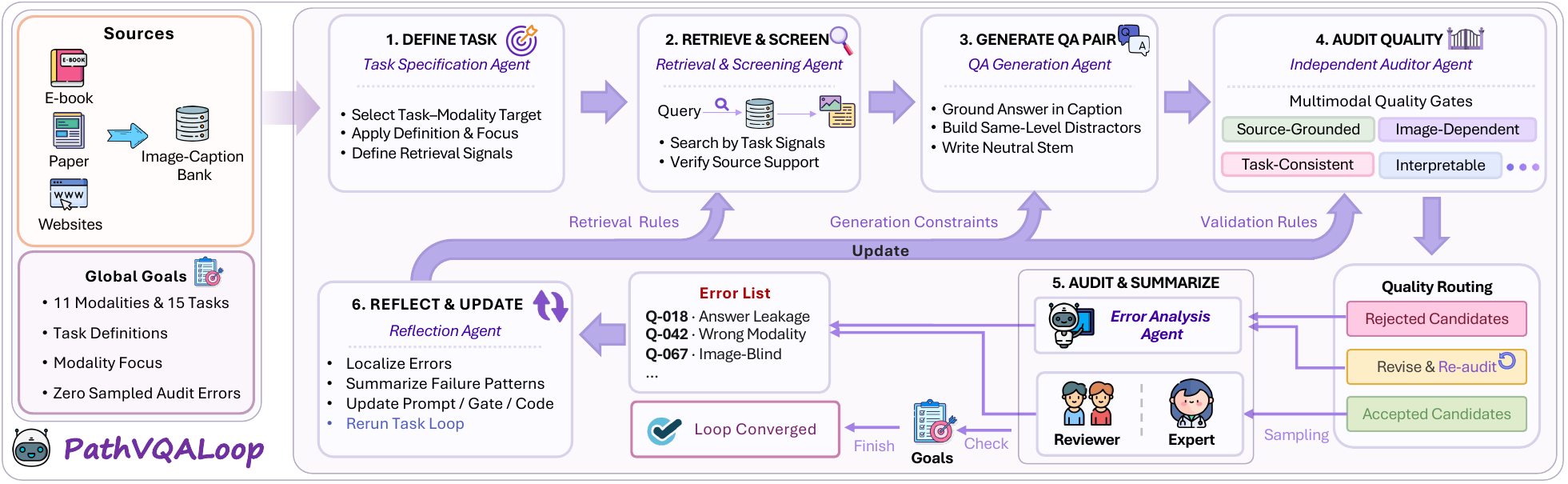} 
\caption{Overview of PathVQALoop. Role-specific agents define task targets, retrieve and screen source-supported image--caption pairs, generate source-grounded QA pairs, and audit and route candidates by quality. Findings from automated audits and stratified reviewer and pathology-expert audits are fed back to refine subsequent construction rounds.}
\label{fig:pathvqaloop}
\end{figure*}

\begin{figure}[t]
\centering

\includegraphics[width=\linewidth]{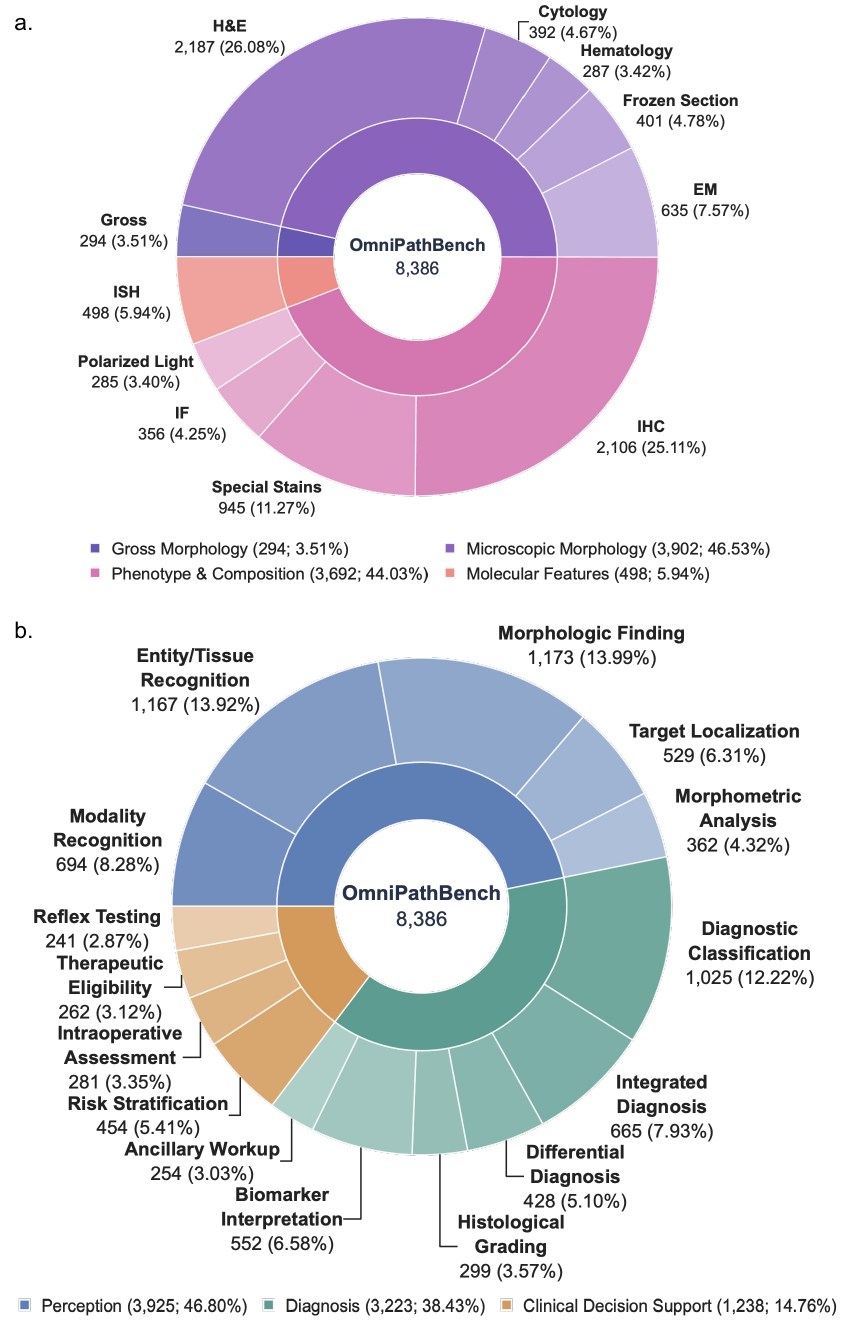} 
\caption{Question distribution in OmniPathBench across (a) pathology modalities and (b) pathology tasks.}
\label{fig:benchmark_distribution}
\end{figure}

\begin{table*}[t]
\centering
\small
\renewcommand{\arraystretch}{1.15}
\setlength{\tabcolsep}{1mm} 
\begin{tabular}{l|c|*{5}{c}|*{4}{c}|c|c}
\hline\hline
\textbf{Systems} & \multicolumn{1}{c|}{\shortstack{\textbf{Gross} \\ \textbf{Morph.}}} & \multicolumn{5}{c|}{\textbf{Microscopic Morphology}} & \multicolumn{4}{c|}{\textbf{Phenotype \& Composition}} & \multicolumn{1}{c|}{\shortstack{\textbf{Molecular} \\ \textbf{Features}}} & \textbf{Overall} \\
\cline{2-2}\cline{3-7}\cline{8-11}\cline{12-12}
~ & \textbf{Gross} & \textbf{H\&E} & \textbf{Cyto.} & \textbf{Hema.} & \textbf{Frozen} & \textbf{EM} & \textbf{IHC} & \textbf{SS} & \textbf{IF} & \textbf{Pol.} & \textbf{ISH} & \\
\textit{$N$} & 294 & 2,187 & 392 & 287 & 401 & 635 & 2,106 & 945 & 356 & 285 & 498 & 8,386 \\
\hline
\multicolumn{13}{c}{\textbf{Closed-Source General-Purpose MLLMs}} \\
\hline
Gemini-3.1-Pro (2026) & \underline{52.81} & \textbf{56.92} & \textbf{59.28} & \textbf{55.46} & \underline{52.54} & \textbf{49.61} & \underline{58.20} & \textbf{55.50} & \textbf{66.39} & \textbf{73.37} & \textbf{73.84} & \textbf{58.20} \\
Claude-Opus-4.8 (2026) & 52.28 & \underline{54.97} & \underline{52.07} & \underline{54.04} & \textbf{52.69} & \underline{45.52} & \textbf{58.99} & 44.57 & 58.28 & \underline{69.81} & \underline{71.47} & \underline{55.35} \\
GPT-5.5 (2026) & \textbf{55.20} & 49.13 & 43.36 & 45.57 & 52.11 & 39.66 & 53.91 & 43.39 & \underline{60.88} & 61.39 & 61.40 & 50.58 \\
\hline
\multicolumn{13}{c}{\textbf{Open-Source General-Purpose MLLMs}} \\
\hline
Qwen3.5-122B (2026) & 46.56 & 46.36 & 43.79 & 45.79 & 50.37 & 35.29 & 51.21 & 41.54 & 53.97 & 61.39 & 55.97 & 47.66 \\
Qwen3.5-35B (2026) & 50.13 & 46.92 & 42.97 & 45.99 & 45.87 & 34.77 & 50.36 & 37.16 & 53.11 & 56.30 & 53.49 & 46.58 \\
Qwen3.5-9B (2026) & 42.23 & 38.82 & 38.84 & 37.75 & 44.32 & 29.53 & 45.61 & 31.80 & 45.97 & 47.78 & 46.72 & 40.45 \\
\hline
\multicolumn{13}{c}{\textbf{Open-Source Medical MLLMs and Agents}} \\
\hline
LingShu-32B (2025) & 42.45 & 36.97 & 38.46 & 32.23 & 33.36 & 31.45 & 41.82 & 29.56 & 47.40 & 50.82 & 48.91 & 38.48 \\
MedGemma-27B (2025) & 33.06 & 31.58 & 26.05 & 31.14 & 35.41 & 21.65 & 30.09 & 20.97 & 42.53 & 39.25 & 40.66 & 30.48 \\
MedAgent-Pro (2025) & 41.04 & 38.74 & 33.64 & 39.45 & 45.02 & 34.69 & 44.82 & 30.77 & 47.92 & 45.39 & 49.60 & 40.49 \\
MMedAgent (2024) & 26.33 & 26.23 & 21.12 & 24.07 & 27.04 & 19.04 & 25.08 & 18.36 & 33.17 & 33.02 & 30.79 & 25.03 \\
\hline
\multicolumn{13}{c}{\textbf{Pathology-Specific MLLMs and Agents}} \\
\hline
Patho-R1-7B (2025) & 40.63 & 49.25 & 46.35 & 40.28 & 51.16 & 36.77 & 50.58 & \underline{47.01} & 55.43 & 63.67 & 52.37 & 48.67 \\
PathGen-LLaVA (2024) & 25.95 & 43.65 & 37.33 & 32.64 & 44.48 & 27.40 & 43.68 & 33.82 & 38.21 & 47.70 & 44.65 & 40.03 \\
Quilt-LLaVA (2023) & 22.57 & 26.57 & 23.04 & 22.40 & 31.84 & 16.53 & 24.63 & 18.16 & 23.79 & 32.35 & 34.09 & 24.71 \\
Patho-AgenticRAG (2025) & 30.57 & 36.01 & 35.57 & 30.24 & 38.26 & 26.35 & 38.76 & 30.26 & 40.84 & 41.65 & 42.55 & 35.81 \\
\hline\hline
\end{tabular}%
\caption{Modality-wise performance (\%) on OmniPathBench. Bold and underlined values indicate the highest and second-highest point estimates per column. Cyto.: cytology; Hema.: hematology; SS: special stains; Pol.: polarized light}
\label{tab:results_by_modality}
\end{table*}

\begin{table*}[t]
\centering
\small
\renewcommand{\arraystretch}{1.18}
\setlength{\tabcolsep}{0.8mm} 
\begin{tabular}{@{}l|*{5}{c}|*{6}{c}|*{4}{c}|c@{}}
\hline\hline
\textbf{Systems} & \multicolumn{5}{c|}{\textbf{Perception}} & \multicolumn{6}{c|}{\textbf{Diagnosis}} & \multicolumn{4}{c|}{\textbf{Clinical Decision Support}} & \textbf{Overall} \\
\cline{2-6}\cline{7-12}\cline{13-16}
 & \textbf{MR} & \textbf{ETR} & \textbf{MF} & \textbf{TL} & \textbf{MA} & \textbf{DC} & \textbf{ID} & \textbf{DD} & \textbf{HG} & \textbf{BI} & \textbf{AW} & \textbf{RS} & \textbf{IA} & \textbf{TE} & \textbf{RT} & \\
\textit{$N$} & 694 & 1,167 & 1,173 & 529 & 362 & 1,025 & 665 & 428 & 299 & 552 & 254 & 454 & 281 & 262 & 241 & 8,386 \\
\hline
\multicolumn{17}{c}{\textbf{Closed-Source General-Purpose MLLMs}} \\
\hline
Gemini-3.1-Pro (2026) & \textbf{61.98} & \textbf{56.57} & \textbf{65.01} & \textbf{66.36} & \underline{64.32} & \textbf{31.86} & \textbf{51.67} & \textbf{63.71} & \textbf{64.15} & \textbf{70.94} & \textbf{46.15} & \underline{69.83} & 43.56 & 75.74 & 67.38 & \textbf{58.20} \\
Claude-Opus-4.8 (2026) & 52.75 & \underline{48.32} & \underline{61.82} & \underline{62.11} & \textbf{67.79} & 25.11 & \underline{45.53} & \underline{59.90} & \underline{64.11} & \underline{65.00} & \underline{43.88} & \textbf{73.39} & 59.13 & \textbf{88.11} & \textbf{84.49} & \underline{55.35} \\
GPT-5.5 (2026) & 51.75 & 41.76 & 57.73 & 59.94 & 61.69 & 21.52 & 41.15 & 58.08 & 51.91 & 61.68 & 37.98 & 66.24 & 54.27 & \underline{80.69} & \underline{73.75} & 50.58 \\
\hline
\multicolumn{17}{c}{\textbf{Open-Source General-Purpose MLLMs}} \\
\hline
Qwen3.5-122B (2026) & 48.77 & 44.77 & 54.11 & 56.73 & 55.65 & 20.71 & 33.51 & 55.76 & 49.05 & 54.43 & 35.37 & 59.34 & 54.03 & 75.53 & 70.35 & 47.66 \\
Qwen3.5-35B (2026) & 47.29 & 40.52 & 55.30 & 51.27 & 53.30 & 20.65 & 32.13 & 53.99 & 52.16 & 53.27 & 37.92 & 61.95 & 50.45 & 74.08 & 71.63 & 46.58 \\
Qwen3.5-9B (2026) & 41.01 & 33.40 & 46.64 & 45.96 & 52.98 & 13.90 & 27.66 & 41.94 & 47.56 & 49.17 & 31.22 & 56.52 & 53.93 & 68.47 & 62.07 & 40.45 \\
\hline
\multicolumn{17}{c}{\textbf{Open-Source Medical MLLMs and Agents}} \\
\hline
LingShu-32B (2025) & 37.70 & 31.25 & 42.92 & 47.40 & 45.30 & 14.89 & 34.55 & 46.28 & 43.95 & 44.50 & 30.03 & 48.82 & 41.09 & 69.26 & 54.07 & 38.48 \\
MedGemma-27B (2025) & 22.34 & 24.09 & 34.39 & 35.63 & 32.13 & 9.80 & 25.32 & 38.54 & 39.19 & 31.88 & 20.24 & 42.08 & 51.41 & 63.11 & 55.14 & 30.48 \\
MedAgent-Pro (2025) & 43.33 & 32.35 & 45.08 & 42.27 & 47.33 & 14.40 & 26.23 & 47.21 & 45.16 & 47.01 & 31.86 & 56.42 & \textbf{60.79} & 73.59 & 72.16 & 40.49 \\
MMedAgent (2024) & 20.38 & 24.74 & 23.81 & 31.06 & 24.75 & 10.06 & 23.26 & 34.51 & 29.98 & 24.95 & 19.89 & 35.36 & 41.49 & 42.10 & 27.05 & 25.03 \\
\hline
\multicolumn{17}{c}{\textbf{Open-Source Pathology-Specific MLLMs and Agents}} \\
\hline
Patho-R1-7B (2025) & \underline{61.17} & 44.99 & 55.48 & 53.75 & 42.57 & \underline{27.37} & 41.71 & 50.55 & 53.66 & 51.24 & 43.54 & 54.26 & \underline{59.34} & 71.28 & 47.62 & 48.67 \\
PathGen-LLaVA (2024) & 39.66 & 36.09 & 49.05 & 47.33 & 36.60 & 20.90 & 34.18 & 39.41 & 46.60 & 44.41 & 27.78 & 48.61 & 47.62 & 68.34 & 43.02 & 40.03 \\
Quilt-LLaVA (2023) & 19.67 & 20.05 & 24.71 & 26.53 & 27.87 & 8.71 & 20.09 & 30.21 & 36.87 & 26.41 & 17.66 & 34.01 & 47.24 & 53.03 & 37.77 & 24.71 \\
Patho-AgenticRAG (2025) & 40.20 & 32.43 & 40.35 & 38.45 & 29.10 & 16.14 & 32.69 & 40.52 & 40.41 & 37.96 & 30.16 & 41.43 & 50.90 & 62.60 & 43.47 & 35.81 \\
\hline\hline
\end{tabular}%
\caption{Task-wise performance (\%) on OmniPathBench. Bold and underlined values indicate the best and second-best scores per column. MR: modality recognition; ETR: entity/tissue recognition; MF: morphologic finding; TL: target localization; MA: morphometric analysis; DC: diagnostic classification; ID: integrated diagnosis; DD: differential diagnosis; HG: histological grading; BI: biomarker interpretation; AW: ancillary workup; RS: risk stratification; IA: intraoperative assessment; TE: therapeutic eligibility; RT: reflex testing.}
\label{tab:results_by_task}
\end{table*}

\section{OmniPathBench}

OmniPathBench is an ROI-level benchmark designed to evaluate MLLMs and medical agents across diverse pathology modalities and tasks. It comprises 5,662 images and 8,386 image-grounded questions (4,127 open-ended and 4,259 closed-ended). Its dual-axis design separates the visual evidence presented from the interpretive endpoint requested. The modality dimension covers 11 modalities organized into four groups according to their predominant visual evidence, while the task dimension comprises 15 endpoint-oriented tasks spanning Perception, Diagnosis, and Clinical Decision Support. Each question receives a primary modality and task label, enabling separate modality-wise and task-wise evaluation. Figures~\ref{fig:benchmark_overview} and~\ref{fig:benchmark_distribution} summarize the benchmark design and question distributions, respectively. To support scalable construction with continuous quality control, we develop PathVQALoop, a feedback-driven agentic loop that iteratively refines retrieval, generation, and validation based on recurring error patterns identified through audits (Figure~\ref{fig:pathvqaloop}).

\subsection{Modality Dimension: Pathological Visual Evidence}

In OmniPathBench, \emph{pathology modality} is an operational term for a clinically distinct, visually interpreted pathology examination rather than a category defined solely by imaging physics. Examinations are retained as separate modalities when they differ in their predominant visual evidence or interpretation conventions. Under this definition, OmniPathBench covers 11 image-based modalities organized into four groups according to the predominant type of visual evidence provided by each examination. This organization enables evaluation of whether MLLMs can interpret the examination-specific signals used in pathological diagnosis and pathology-informed clinical decisions.

\textbf{Gross Morphology} represents specimen-level visual evidence, including specimen appearance, lesion extent, interfaces, and margins. \textbf{Microscopic Morphology} comprises H\&E histology for assessing tissue architecture and invasion; general cytomorphology for characterizing cellular morphology and background features; hematology cytomorphology for evaluating lineage and maturation; frozen sections for assessing lesion type and margin status; and electron microscopy (EM) for resolving ultrastructural features and deposits. Frozen section is retained separately because its rapid preparation, characteristic artifacts, and time-constrained interpretation distinguish it from routine permanent sections. \textbf{Phenotype \& Composition} comprises immunohistochemistry (IHC) for assessing protein expression and localization; special stains for identifying tissue constituents, organisms, and deposits; immunofluorescence (IF) for characterizing deposition patterns and distribution; and polarized-light microscopy for evaluating birefringence and crystal morphology. \textbf{Molecular Features} comprises image-based in situ hybridization (ISH) for evaluating spatial nucleic-acid signals, including signal presence, count, distribution, ratios, and rearrangement patterns. Non-image molecular assays are outside the benchmark scope.

The four groups provide a clinically interpretable organization of the 11 modalities rather than an exhaustive or mutually exclusive taxonomy of pathology technologies or a mandatory diagnostic sequence. Each question is assigned one primary modality, defined as the examination providing the principal visual evidence required for its requested answer. Detailed modality definitions and adjudication rules for ambiguous cases are provided in Appendix~\ref{app:modality_definitions}.

\subsection{Task Dimension: Pathology Capabilities}
\label{subsec:tasks}

Pathology interpretation extends beyond recognizing what is visible in an image: the same visual evidence may need to be characterized or measured, synthesized into a diagnostic assessment, or applied to a bounded downstream decision~\cite{ogut2025artificial}. We therefore organize pathology questions into 15 tasks according to their requested endpoints. As shown in Figure~\ref{fig:benchmark_overview}, these tasks form three capability groups: Perception, Diagnosis, and Clinical Decision Support.

\textbf{Perception} evaluates the direct extraction of modality-native visual evidence. It comprises five tasks: Modality Recognition, Entity/Tissue Recognition, Morphologic Finding, Morphometric Analysis, and Target Localization. Together, these tasks examine whether a model can identify the examination, recognize the depicted biological entity, characterize visible abnormalities, quantify relevant attributes, and localize targets in anatomical or relative spatial terms. This decomposition separates failures of basic visual readout from errors arising during subsequent diagnostic interpretation.
\textbf{Diagnosis} evaluates how pathological evidence supports diagnostic inference and workup. Ancillary Workup and Differential Diagnosis probe test selection and competing diagnoses, respectively; Biomarker Interpretation and Histological Grading assess the application of assay- or morphology-based criteria; and Diagnostic Classification and Integrated Diagnosis evaluate assignment of a disease entity and synthesis of complementary evidence into a final formulation, respectively.
\textbf{Clinical Decision Support} further examines whether pathology findings can inform bounded downstream judgments through Intraoperative Assessment, Risk Stratification, Reflex Testing, and Therapeutic Eligibility.

Each question targets a single requested endpoint and receives one task label, enabling mutually exclusive task-wise evaluation. Detailed operational definitions and inclusion and exclusion criteria are provided in Appendix~\ref{app:task_definitions}, with illustrative items in Appendix~\ref{app:representative_items}.

\subsection{Benchmark Construction with PathVQALoop}
\label{subsec:construction}

\paragraph{Data Preparation.}
We assemble approximately 150,000 image--caption pairs from professional pathology textbooks, authoritative pathology websites, and scientific literature, retaining relevant context and source provenance. Source text is used only during construction and verification. Detailed preprocessing procedures are provided in Appendix~\ref{app:data_preprocessing}.

\paragraph{PathVQALoop.}
Constructing questions across heterogeneous pathology modalities and tasks requires scalable generation and iterative quality control. Fully manual authoring is difficult to scale, whereas static generate-and-filter pipelines typically require manual localization of failure sources and do not systematically incorporate audit findings into subsequent construction rounds. We therefore introduce PathVQALoop, a feedback-driven agentic loop illustrated in Figure~\ref{fig:pathvqaloop}, with GPT-5.4 serving as the backbone LLM for the construction agents. The construction process proceeds through six stages:

\textbf{Stage 1: Define Task.} Guided by the remaining per-task and per-modality coverage gaps, the Task Specification Agent combines the relevant task definition and modality focus to derive retrieval cues and an intended endpoint. The working task--modality target guides candidate retrieval, while the final assignment is determined after screening.
\textbf{Stage 2: Retrieve and Screen.} The Retrieval \& Screening Agent retrieves candidates and jointly examines each image--caption pair to identify the supported task endpoints and determine the primary modality. Records that cannot support a valid image-grounded question are discarded, while supported endpoints are routed to the corresponding task-specific generation process.
\textbf{Stage 3: Generate QA Pair.} For each confirmed assignment, the QA Generation Agent first establishes an answer supported by the source evidence and then generates a question that conforms to the corresponding task definition and requested endpoint, together with semantically matched distractors when required.
\textbf{Stage 4: Audit Quality.}
The Independent Auditor Agent applies an evolving set of multimodal quality gates using independent assessments from Gemini-3-Flash and Claude-Opus-4.6, with disagreements adjudicated by a third model. Candidates are routed to \emph{Rejected Candidates}, \emph{Revise \& Re-audit}, or \emph{Accepted Candidates}. The QA Generation Agent revises flagged candidates according to the audit feedback, after which they re-enter Stage~4.
\textbf{Stage 5: Audit and Summarize.}
Reviewers and pathology experts audit separate 130-item stratified samples after every 500 and 2,000 accepted questions, respectively. The Error Analysis Agent analyzes the item-level causes of automatically rejected and revision cases, while errors and rationales identified by reviewers and experts are recorded directly. These findings are consolidated into a unified Error List.
\textbf{Stage 6: Reflect and Update.}
Using the Error List and provenance traces, the Reflection Agent identifies recurring failure patterns, traces them to construction prompts, quality gates, or implementation code, and estimates their affected scope. The implicated components are then revised, and affected candidates, including previously accepted items, are returned to the relevant construction stage and re-audited. Newly identified recurring failure modes are incorporated by adding or refining quality gates.

The loop terminates when every task and modality is represented by at least 200 accepted questions and the latest periodic stratified audit yields zero observed errors. The accepted pool then undergoes post-processing and a final stratified audit, with any detected error returned to the loop. Further construction and audit details are provided in Appendix~\ref{app:pathvqaloop_details}.

\section{Experiments}
\label{sec:experiments}

\subsection{Experimental Setup}
\label{subsec:setup}

We evaluate 14 systems, comprising 11 MLLMs and three medical agents, in four groups: closed-source general-purpose MLLMs (Gemini-3.1-Pro, Claude-Opus-4.8, and GPT-5.5), open-source general-purpose MLLMs (Qwen3.5-9B, Qwen3.5-35B-A3B, and Qwen3.5-122B-A10B)~\cite{qwen35blog}, open-source medical MLLMs and agents (LingShu-32B~\cite{xu2025lingshu}, MedGemma-27B~\cite{sellergren2025medgemma}, MedAgent-Pro~\cite{wang2026medagent}, and MMedAgent~\cite{li2024mmedagent}), and open-source pathology-specific MLLMs and agents (Patho-R1-7B~\cite{zhang2026patho}, PathGen-LLaVA~\cite{sun2025pathgen}, Quilt-LLaVA~\cite{seyfioglu2024quilt}, and Patho-AgenticRAG~\cite{zhang2026pathoagenticrag}). Closed-ended items receive binary correctness scores, while open-ended responses are evaluated with WSI-Precision~\cite{liang2025wsi}. Following MEGA-Bench's normalization of heterogeneous metrics~\cite{chen2025mega}, all item-level scores are mapped to $[0,1]$. The score for each reporting subset is then computed as the arithmetic mean over its questions. Format-specific results and implementation details are provided in Appendix~\ref{app:evaluation_details}.

\subsection{Main Benchmark Results}
\label{subsec:main_results}

\textbf{Overall performance.} As shown in Tables~\ref{tab:results_by_modality} and~\ref{tab:results_by_task}, Gemini-3.1-Pro achieves the highest score (58.20\%), exceeding Claude-Opus-4.8 by 2.85 points and GPT-5.5 by 7.62 points. This aligns with recent medical benchmarks where Gemini models generally outperform GPT and Claude~\cite{xu2025lingshu,ning2025unimedvl}. Proprietary models hold the top three positions, with Gemini leading the strongest open-source system by 9.53 points. Notably, the compact pathology-tuned Patho-R1 (48.67\%) slightly surpasses the substantially larger general-purpose Qwen3.5-122B-A10B (47.66\%), demonstrating that small domain-specific models can remain competitive with massive general systems.

\textbf{Modality-wise performance.} As shown in Table~\ref{tab:results_by_modality}, Gemini-3.1-Pro ranks first on eight of the eleven modalities, while Claude-Opus-4.8 leads on frozen sections and IHC, and GPT-5.5 leads on gross pathology. Among open-source systems, Patho-R1 ranks first on seven modalities, consistent with the broad modality coverage of its pathology training corpus~\cite{zhang2026patho}. In contrast, PathGen-LLaVA achieves one of its strongest rankings on H\&E, where it places second among the evaluated open-source medical and pathology models; this pattern is consistent with its morphology-description-oriented training~\cite{sun2025pathgen}. These heterogeneous profiles show that H\&E-centered evaluation with limited coverage of other modalities cannot fully characterize performance across pathology modalities, motivating systematic modality-resolved evaluation.

\textbf{Task-wise performance.} Table~\ref{tab:results_by_task} reveals a consistent gap between Perception and Diagnosis: all 14 systems score higher on Perception, including Gemini-3.1-Pro (62.09\% vs.\ 50.99\%), Patho-R1 (51.94\% vs.\ 41.21\%), and Qwen3.5-122B-A10B (50.88\% vs.\ 37.57\%). Across systems, Morphologic Finding averages 46.88\% whereas Diagnostic Classification averages only 18.29\%, suggesting that extracting visible pathological findings remains more tractable than assigning them to a specific disease entity. Clinical Decision Support achieves a higher cross-system mean of 57.06\%, with Claude-Opus-4.8, GPT-5.5, and Gemini-3.1-Pro occupying the top three positions. As these tasks require applying medical knowledge and conditional decision rules to pathological findings, these higher scores reflect combined visual interpretation and knowledge-based reasoning rather than visual capability alone. PathGen-LLaVA remains competitive on Perception, ranking second among the evaluated open-source medical and pathology systems, aligning with its morphology-description-oriented supervision. More broadly, task-level leaders and model rankings vary across individual tasks, indicating no system maintains a uniform advantage and motivating task-resolved evaluation beyond a single aggregate score.

\textbf{Agent performance.} Under our evaluation settings, the evaluated agents do not show a consistent overall-score advantage over standalone MLLMs. MedAgent-Pro scores 40.49\%, comparable to Qwen3.5-9B at 40.45\%, while Patho-AgenticRAG and MMedAgent obtain 35.81\% and 25.03\%, respectively. The published configurations of MedAgent-Pro and MMedAgent do not include dedicated pathology analysis tools~\cite{li2024mmedagent,wang2026medagent}. Patho-AgenticRAG trails its Patho-R1 backbone by 12.86 points; however, because its original retrieval knowledge base is not publicly available, our evaluation does not reproduce the complete RAG setting, and its result should be interpreted as a constrained reproduction rather than an intrinsic limitation of the agent architecture. These findings highlight the need for pathology-specific tools and fully reproducible retrieval resources in future medical agent systems.

\textbf{Comparison with pathologists.} Table~\ref{tab:results_evl150_task_family} compares two junior pathologists with four representative MLLMs on the stratified 150-question subset. The pathologists obtain a mean overall score of 61.84\%, between Claude-Opus-4.8 (60.97\%) and GPT-5.5 (62.09\%). Across task families, Gemini-3.1-Pro leads Perception, the pathologists achieve the same Diagnosis point estimate as Gemini-3.1-Pro, and GPT-5.5 and Claude-Opus-4.8 lead Clinical Decision Support. Full comparative results are provided in Appendix~\ref{app:pathologist_results}.

\begin{table}[t]
\centering
\small
\renewcommand{\arraystretch}{1.12}
\setlength{\tabcolsep}{0.8mm}
\begin{tabular}{l|cccc}
\hline\hline
\textbf{Models / Readers} & \textbf{Perception} & \textbf{Diagnosis} &
\textbf{CDS} & \textbf{Overall} \\
\textit{$N$} & 50 & 60 & 40 & 150 \\
\hline
Gemini-3.1-Pro (2026) & \textbf{64.67} & \textbf{64.50} & 60.00 &
\textbf{63.36} \\
Claude-Opus-4.8 (2026) & 59.20 & 53.50 & \underline{74.38} & 60.97 \\
GPT-5.5 (2026) & \underline{60.87} & \underline{54.67} & \textbf{74.75} &
\underline{62.09} \\
Patho-R1-7B (2025) & 59.27 & 50.17 & 57.21 & 55.08 \\
\hline
Junior Pathologists & 53.33 & \textbf{64.50} & 68.50 & 61.84 \\
\hline\hline
\end{tabular}
\caption{Performance (\%) of representative MLLMs and junior pathologists on the stratified 150-question subset.}
\label{tab:results_evl150_task_family}
\end{table}

\subsection{Validation Studies}
\label{subsec:validation}


We assess the visual grounding of OmniPathBench and the effectiveness of PathVQALoop through complementary experiments. \textbf{Image dependence.} We evaluate three proprietary MLLMs on closed-ended questions with and without images. Removing images reduces accuracy from 74.31\% to 32.59\% for Gemini-3.1-Pro, from 68.84\% to 33.55\% for Claude-Opus-4.8, and from 64.73\% to 29.70\% for GPT-5.5, demonstrating substantial reliance on visual evidence. \textbf{PathVQALoop effectiveness.} To evaluate its automated component, we compare it with single-pass generation on the same 90 task-stratified targets, with reviewer and pathology-expert feedback disabled in both conditions. A subsequent human audit yields valid-question rates of 72.2\% and 37.8\%, respectively. Detailed image-ablation results are provided in Appendix~\ref{app:no_image_ablation}. Additional analyses of human-review rejection rates across PathVQALoop iterations and token consumption are reported together in Appendix~\ref{app:construction_analysis}.

\section{Conclusion}
\label{sec:conclusion}
We introduced OmniPathBench, an ROI-level benchmark comprising 5,662 images and 8,386 image-grounded questions across 11 pathology modalities and 15 tasks. Its dual-axis design supports modality- and task-resolved evaluation, moving beyond H\&E-centered evaluation and a single pooled score. Across 11 MLLMs and three medical agents, model rankings vary substantially by modality and task; no system leads across all categories, and the highest overall score is 58.20\%. To enable scalable construction with continuous quality control, we further developed PathVQALoop, a feedback-driven agentic framework. OmniPathBench is currently limited by its reliance on educational and scientific image sources, uneven representation across modalities and tasks, and sparse modality--task intersections that limit reliable joint analysis. Future work will incorporate real-world clinical data, expand underrepresented categories, and improve construction efficiency.

\section*{Acknowledgments} This study was supported by the National Natural Science Foundation of China (Grant 62576216), the Zhejiang Provincial Natural Science Foundation (Grant MS27F020011), the Guangdong Provincial Key Laboratory (Grant 2023B1212060076), the Yongjiang Technology Innovation Project (Grant 2022A-097-G), and the Intelligent Computing Center of Shenzhen University.

\bibliography{aaai2027}

\clearpage

\appendix
\setcounter{secnumdepth}{2}
\setcounter{table}{0}
\setcounter{figure}{0}
\setcounter{equation}{0}
\renewcommand{\thetable}{S\arabic{table}}
\renewcommand{\thefigure}{S\arabic{figure}}
\renewcommand{\theequation}{S\arabic{equation}}

\lstdefinestyle{omniprompt}{
  basicstyle=\ttfamily\small,
  breaklines=true,
  breakatwhitespace=true,
  breakautoindent=false,
  breakindent=0pt,
  columns=fullflexible,
  numbers=none,
  frame=single,
  framerule=0.3pt,
  xleftmargin=3pt,
  xrightmargin=3pt,
  aboveskip=4pt,
  belowskip=5pt,
  showstringspaces=false
}
\newenvironment{OmniPromptBlock}{%
  \par\noindent
}{%
  \par
}

\section{OmniPathBench Details}
\label{app:benchmark_details}

\subsection{Pathology Modality Definitions}
\label{app:modality_definitions}

We use \emph{pathology modality} as an operational term for a clinically
distinct, visually interpreted examination. Examinations are retained
separately when their predominant visual evidence or interpretation conventions
differ. The four evidence groups are reporting strata based on predominant
visual evidence rather than mutually exclusive biological or technical classes.

Table~\ref{tab:modality_definitions} specifies the representative visual
evidence and modality-specific focus used during retrieval and construction,
together with an illustrative example image. Ambiguous assignment cases are
addressed below.

\begin{table*}[t]
\centering
\small
\setlength{\tabcolsep}{2.5pt}
\renewcommand{\arraystretch}{1.12}
\begin{tabular}{>{\raggedright\arraybackslash}p{0.14\textwidth}
                >{\raggedright\arraybackslash}p{0.18\textwidth}
                >{\raggedright\arraybackslash}p{0.48\textwidth}
                >{\centering\arraybackslash}m{0.13\textwidth}}
\toprule
\textbf{Evidence group} & \textbf{Modality} &
\textbf{Representative visual evidence and modality-specific focus} &
\textbf{Example image} \\
\addlinespace[4pt]
\midrule
\addlinespace[5pt]
Gross Morphology & Gross examination &
\textit{Evidence:} Specimen and cut-surface morphology. \newline
\textit{Focus:} Lesion size, number, and location; external and cut-surface appearance;
hemorrhage or necrosis; capsule, orientation, margins, and sampled lymph nodes. &
\raisebox{-0.75\height}{\includegraphics[width=0.12\textwidth,height=0.06\textheight,keepaspectratio]{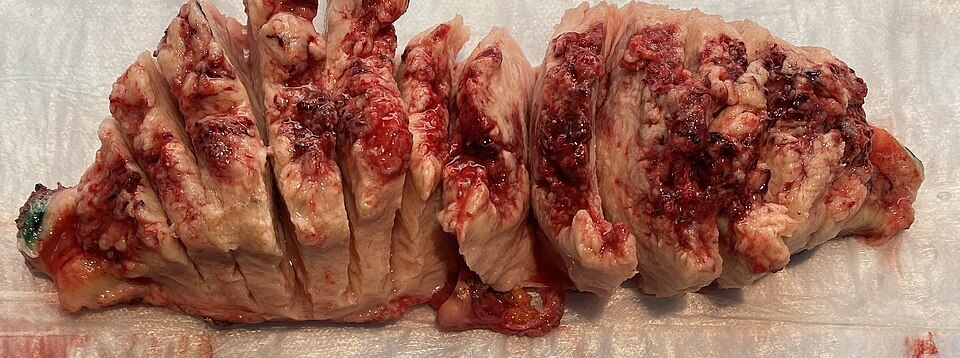}} \\
\addlinespace[4pt]
\midrule
\addlinespace[5pt]
Microscopic Morphology & H\&E &
\textit{Evidence:} Permanent-section architecture and cellular morphology. \newline
\textit{Focus:} Architecture, growth pattern, atypia, mitoses, invasion, necrosis,
stromal response, lymphovascular invasion, perineural invasion, and margin involvement. &
\raisebox{-0.75\height}{\includegraphics[width=0.12\textwidth,height=0.06\textheight,keepaspectratio]{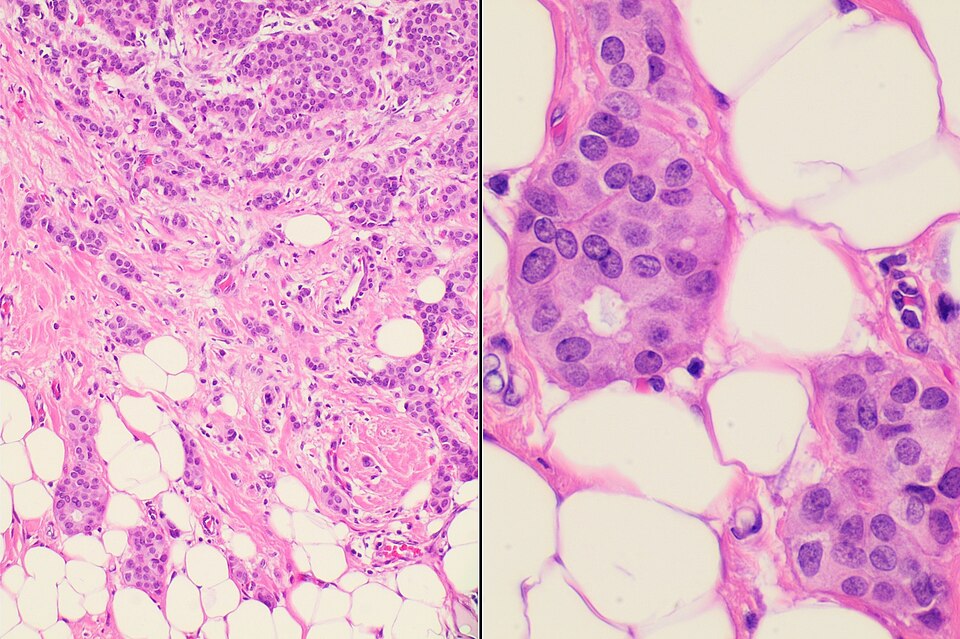}} \\
\addlinespace[7pt]
& General cytomorphology &
\textit{Evidence:} Cellular and background morphology in nonhematologic cytology. \newline
\textit{Focus:} Cell arrangement; nuclear and cytoplasmic features; background necrosis,
inflammation, mucin, or colloid; cellularity and adequacy. &
\raisebox{-0.75\height}{\includegraphics[width=0.12\textwidth,height=0.06\textheight,keepaspectratio]{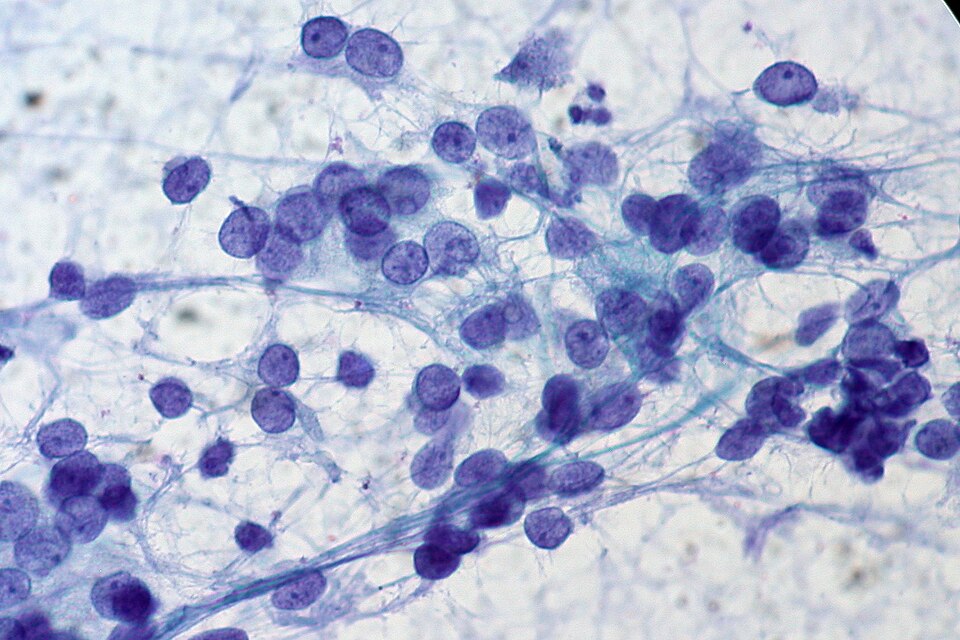}} \\
\addlinespace[7pt]
& Hematology cytomorphology &
\textit{Evidence:} Lineage and maturation in blood and marrow preparations. \newline
\textit{Focus:} Blast proportion and morphology; lineage, maturation, dysplasia,
differential counts, myeloid-to-erythroid ratio, and abnormal populations. &
\raisebox{-0.75\height}{\includegraphics[width=0.12\textwidth,height=0.06\textheight,keepaspectratio]{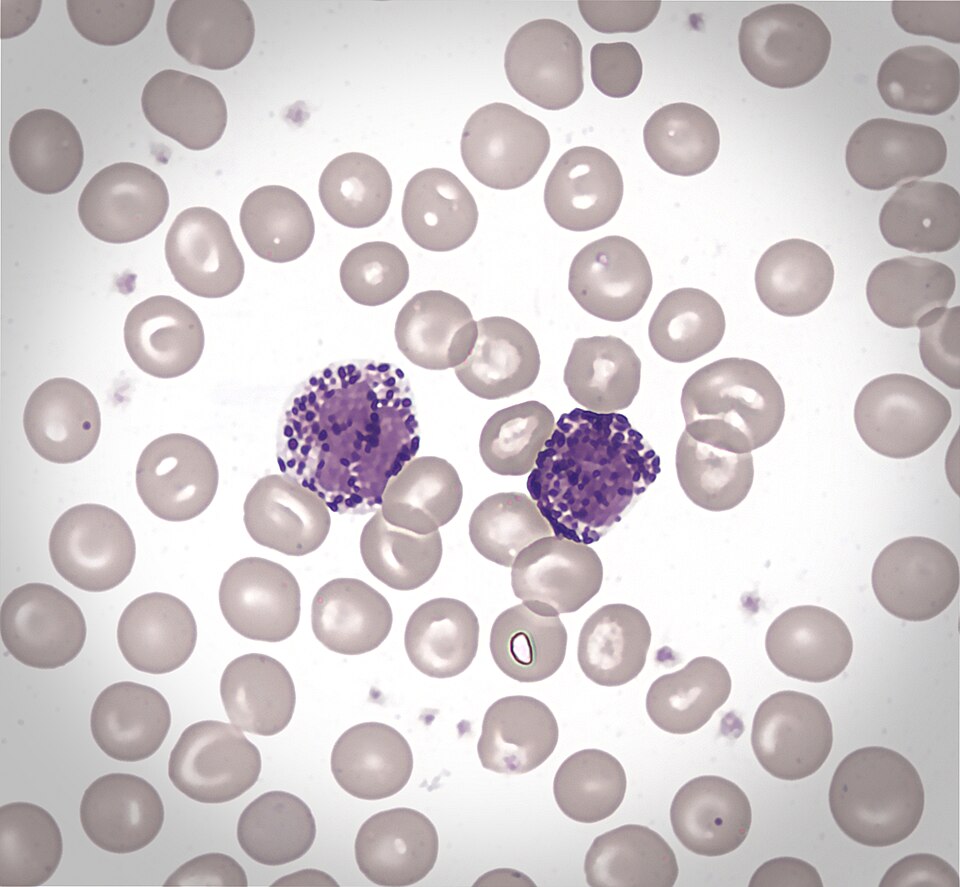}} \\
\addlinespace[7pt]
& Frozen section &
\textit{Evidence:} Rapid intraoperative cryostat morphology. \newline
\textit{Focus:} Morphologic preservation and freezing artifacts; lesion, margin, and nodal
findings; tissue representativeness. &
\raisebox{-0.75\height}{\includegraphics[width=0.12\textwidth,height=0.06\textheight,keepaspectratio]{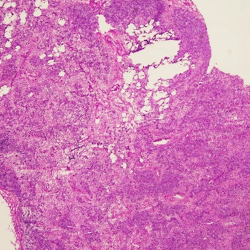}} \\
\addlinespace[7pt]
& Electron microscopy &
\textit{Evidence:} Diagnostic ultrastructure. \newline
\textit{Focus:} Electron-dense deposits, podocyte foot processes, basement membranes,
organized fibrillary or microtubular deposits, organelles, and cilia. &
\raisebox{-0.75\height}{\includegraphics[width=0.12\textwidth,height=0.06\textheight,keepaspectratio]{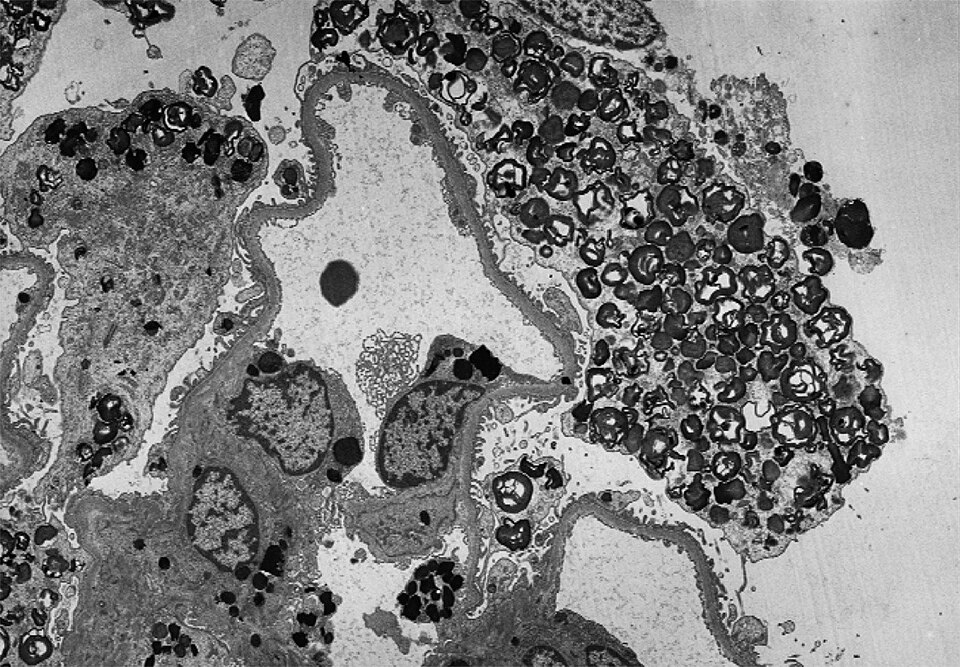}} \\
\addlinespace[4pt]
\midrule
\addlinespace[5pt]
Phenotype \& Composition & Immunohistochemistry &
\textit{Evidence:} Chromogenic antibody expression and localization. \newline
\textit{Focus:} Localization, intensity, proportion, completeness, distribution,
heterogeneity, internal controls, and background. &
\raisebox{-0.75\height}{\includegraphics[width=0.12\textwidth,height=0.06\textheight,keepaspectratio]{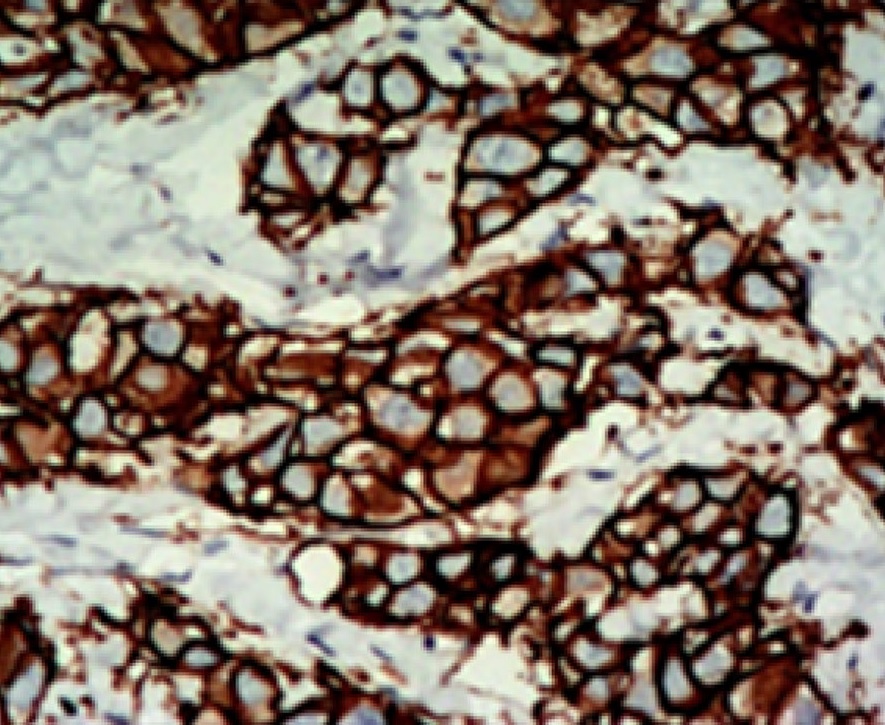}} \\
\addlinespace[7pt]
& Special stains &
\textit{Evidence:} Histochemical visualization of organisms, materials, or tissue constituents. \newline
\textit{Focus:} Presence, intensity, morphology, and distribution of organisms, mucin,
iron, amyloid, collagen, reticulin, and other stain-specific targets. &
\raisebox{-0.75\height}{\includegraphics[width=0.12\textwidth,height=0.06\textheight,keepaspectratio]{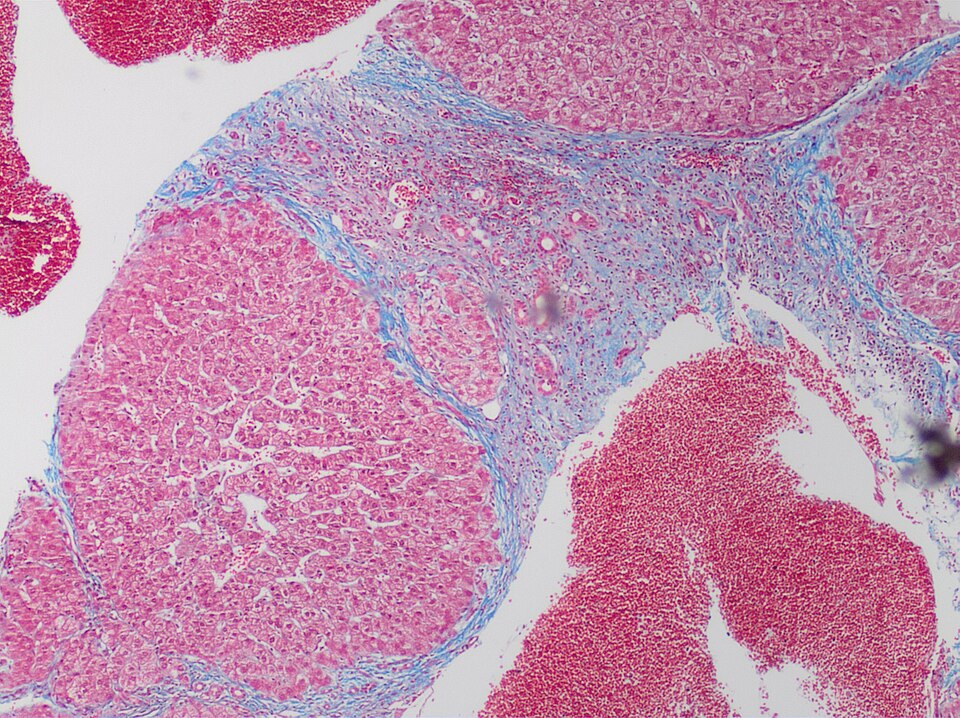}} \\
\addlinespace[7pt]
& Immunofluorescence &
\textit{Evidence:} Fluorescent target or deposit patterns. \newline
\textit{Focus:} Component, tissue compartment, granular versus linear pattern,
intensity, distribution, and extent of involvement. &
\raisebox{-0.75\height}{\includegraphics[width=0.12\textwidth,height=0.06\textheight,keepaspectratio]{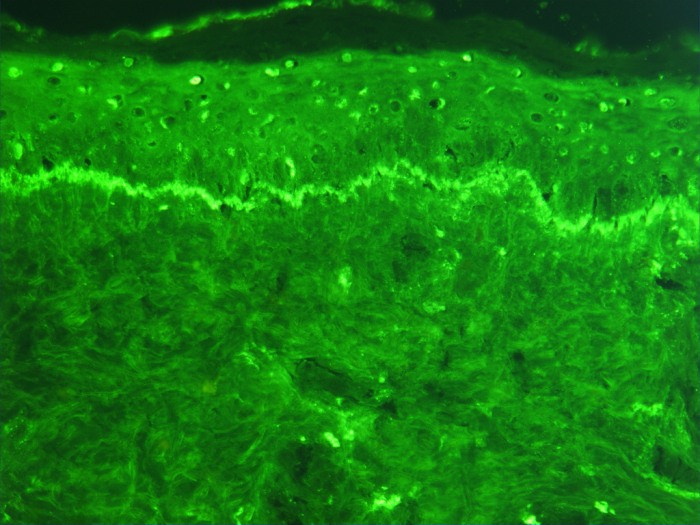}} \\
\addlinespace[7pt]
& Polarized-light microscopy &
\textit{Evidence:} Birefringent materials or crystals. \newline
\textit{Focus:} Presence and intensity of birefringence, apple-green birefringence of
Congo-red-stained amyloid, crystal morphology, birefringence sign when assessable,
and tissue distribution. &
\raisebox{-0.75\height}{\includegraphics[width=0.12\textwidth,height=0.06\textheight,keepaspectratio]{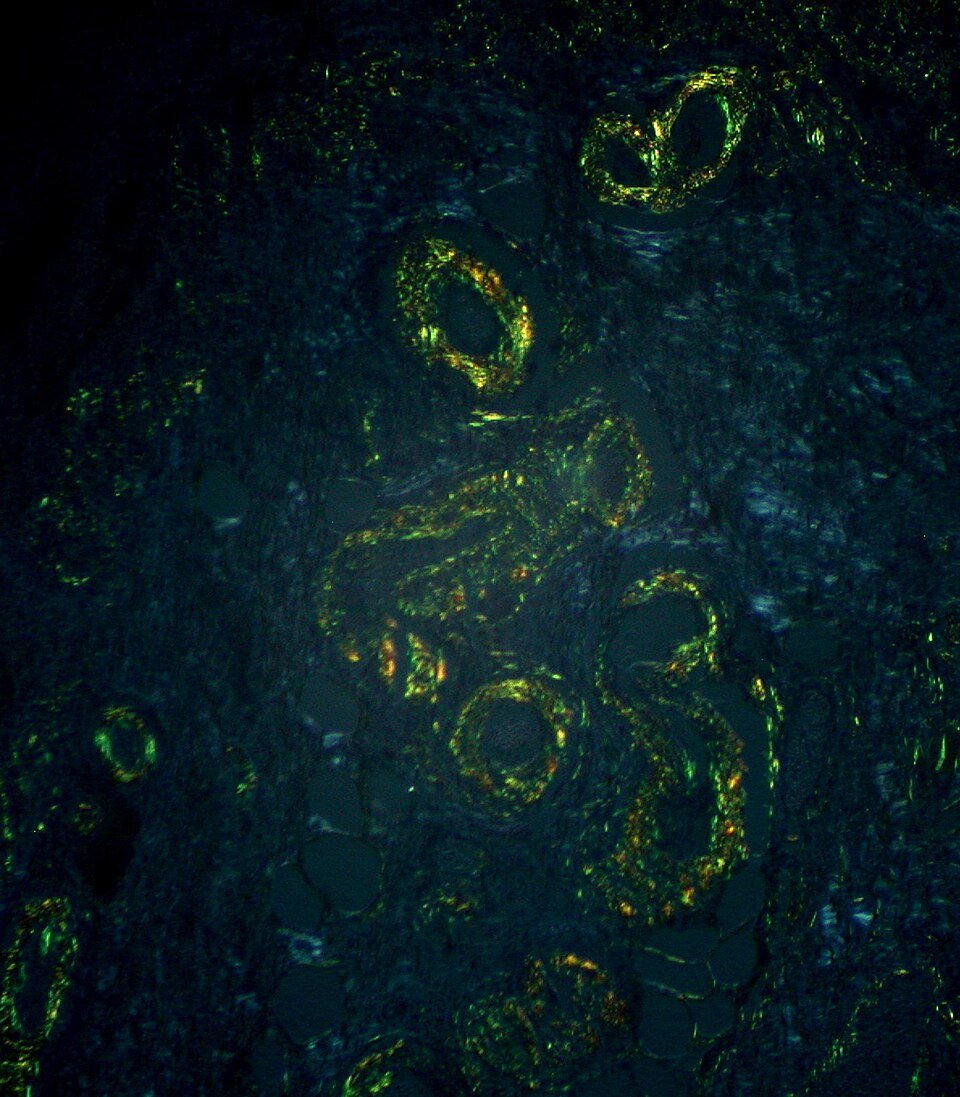}} \\
\addlinespace[4pt]
\midrule
\addlinespace[5pt]
Molecular Features & In situ hybridization &
\textit{Evidence:} Spatial nucleic-acid signals in chromogenic and fluorescence-based ISH,
including FISH. \newline
\textit{Focus:} Signal count, copy number, target-to-control ratio, split or fusion pattern,
positive-cell proportion and distribution, and spatial viral signals. &
\raisebox{-0.75\height}{\includegraphics[width=0.12\textwidth,height=0.06\textheight,keepaspectratio]{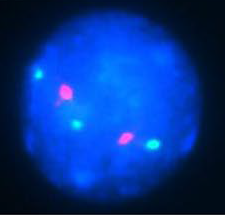}} \\
\addlinespace[4pt]
\bottomrule
\end{tabular}
\caption{Representative visual evidence, modality-specific focus, and example
images for the 11 pathology modalities.}
\label{tab:modality_definitions}
\end{table*}

\paragraph{Assignment boundaries.}
An H\&E-stained frozen section is assigned to H\&E when routine
histomorphology provides the principal visual evidence for the requested
endpoint. It is assigned to Frozen Section only when rapid frozen preparation,
characteristic artifacts, or intraoperative interpretation is integral to that
endpoint. Bone marrow aspirate smears are assigned to hematology
cytomorphology, whereas H\&E-stained bone marrow core-biopsy sections are
assigned to H\&E. Nonhematologic smears, liquid-based preparations, and
fine-needle aspirates are assigned to general cytomorphology. Paraffin-embedded
cytology cell-block sections are assigned according to the displayed assay:
H\&E, IHC, or ISH. When the requested endpoint concerns an ancillary assay,
assignment follows that assay only when its displayed readout provides the
principal visual evidence. Chromogenic antibody labeling is assigned to IHC
and fluorescent antibody labeling to IF. A bright-field special stain is
assigned to Special Stains when the stain reaction is requested and to
Polarized-light Microscopy when birefringence is requested. ISH includes
chromogenic and fluorescence-based implementations, including FISH; non-image
molecular assays are outside this taxonomy.

Each question receives one primary modality for reporting. For a composite
image containing multiple panels or modalities, the primary modality is the
examination that most directly supports the requested endpoint. When multiple
examinations are jointly required, the label follows the modality associated
with the decisive finding in the reference rationale; unresolved cases undergo
pathology review.

\subsection{Pathology Task Definitions}
\label{app:task_definitions}

Table~\ref{tab:task_definitions} specifies the operational definition and
inclusion criterion for each task through its requested endpoint. Exclusion
criteria and adjudication rules for adjacent tasks are provided below.

\begin{table*}[t]
\centering
\small
\setlength{\tabcolsep}{3.5pt}
\renewcommand{\arraystretch}{1.15}
\begin{tabular}{>{\raggedright\arraybackslash}p{0.15\textwidth}
                >{\raggedright\arraybackslash}p{0.23\textwidth}
                >{\raggedright\arraybackslash}p{0.56\textwidth}}
\toprule
\textbf{Family} & \textbf{Task} & \textbf{Requested endpoint} \\
\midrule
Perception & Modality Recognition &
Identify the examination, preparation, stain, assay, or acquisition technique
without interpreting its biological content. \\
& Entity/Tissue Recognition &
Name the depicted organ, tissue, cell, organism, material, or subcellular
structure without assigning a disease entity. \\
& Morphologic Finding &
Describe a qualitative visible feature or pathological change. \\
& Morphometric Analysis &
Return an image-derived count, size, proportion, density, distance, extent, or
raw signal count. \\
& Target Localization &
State the anatomical, tissue, cellular, subcellular, or relative spatial
location of a target. \\
\midrule
Diagnosis & Ancillary Workup &
Select an additional stain, marker panel, molecular test, or examination needed
to resolve diagnostic uncertainty. \\
& Differential Diagnosis &
Identify, prioritize, or exclude competing diagnoses or key mimics without
requiring one final entity. \\
& Biomarker Interpretation &
Interpret a displayed assay readout, including marker identity or status,
intensity, distribution, localization, score, index, or molecular state. \\
& Diagnostic Classification &
Assign the most supported disease entity or subtype, excluding a separate
grade, risk group, or treatment criterion. \\
& Histological Grading &
Assign a morphology-based grade, grade group, differentiation category,
dysplasia level, or formal histopathological score. \\
& Integrated Diagnosis &
Synthesize complementary, non-redundant evidence into a final diagnosis. \\
\midrule
Clinical Decision Support & Reflex Testing &
Determine the targeted next test triggered by a qualifying result under a
predefined cascade, including that no further test is required. \\
& Risk Stratification &
Map pathology evidence to a specified prognostic, recurrence, biological, or
disease-risk group. \\
& Intraoperative Assessment &
Provide an immediate intraoperative judgment on lesion status, margin status,
or specimen adequacy. \\
& Therapeutic Eligibility &
Determine whether established pathology findings satisfy a stated criterion
for a specified therapy or therapy class. \\
\bottomrule
\end{tabular}
\caption{Operational definitions of the 15 pathology tasks.}
\label{tab:task_definitions}
\end{table*}

\paragraph{Inclusion, exclusion, and adjacent-task boundaries.}
A question is included in a task when its requested endpoint matches the
corresponding definition in Table~\ref{tab:task_definitions}; it is excluded
when the requested endpoint belongs to an adjacent task, even if the same
visual evidence could support both.
Entity/Tissue Recognition names an object, Morphologic Finding reports a raw
qualitative visual readout, and Diagnostic Classification names a disease.
Morphometric Analysis reports a raw quantitative visual readout, whereas
Biomarker Interpretation applies an assay-specific interpretation rule, score,
or cutoff. Ancillary Workup selects tests under unresolved uncertainty, whereas
Reflex Testing follows a predefined trigger. Differential Diagnosis retains or
excludes competing hypotheses, Diagnostic Classification requests the most
supported entity, and Integrated Diagnosis explicitly synthesizes complementary
evidence. Histological Grading reports a morphology-based grade, Risk
Stratification reports a risk group, Biomarker Interpretation reports marker
status, and Therapeutic Eligibility applies that status to a treatment
criterion. Intraoperative Assessment is defined by its immediate intraoperative
endpoint rather than by the image preparation alone.

Questions requesting multiple independent terminal outputs are split into
atomic questions or excluded. A composite formulation is retained only when
the requested output constitutes a single Integrated Diagnosis under the
definition above.

\subsection{Illustrative Items}
\label{app:representative_items}

Because the source materials of OmniPathBench are subject to their own
licences, we do not reproduce benchmark images in this appendix.
Tables~\ref{tab:task_examples}--\ref{tab:task_examples_cds} instead present
one illustrative item for each task. Each item pairs an openly licensed image
with a question in the benchmark item format, adapted from a benchmark item of
the same task where a comparable image was available and newly written
otherwise. These image--question pairs, and the example images in
Table~\ref{tab:modality_definitions}, are not part of OmniPathBench and were
not used in any evaluation.

Image sources and licences are listed in
Table~\ref{tab:image_credits}.

\begin{table*}[t]
\centering
\small
\setlength{\tabcolsep}{3pt}
\renewcommand{\arraystretch}{1.08}
\begin{tabular}{@{}lll@{\hspace{10pt}}lll@{}}
\toprule
\multicolumn{3}{@{}l}{\textbf{Modality example images (Table~\ref{tab:modality_definitions})}} &
\multicolumn{3}{l@{}}{\textbf{Task example images (Tables~\ref{tab:task_examples}--\ref{tab:task_examples_cds})}} \\
\textbf{Modality} & \textbf{Credit} & \textbf{Licence} & \textbf{Task} & \textbf{Credit} & \textbf{Licence} \\
\midrule
General cytomorphology & E.~Uthman$^{\ast}$ & CC BY 2.0 & Modality Recognition & M.-C.~Gubler$^{\ast}$ & CC BY 2.0 \\
Frozen section & Safdar et al.\ (2024)$^{\dagger}$ & CC BY 4.0 & Morphologic Finding & Shahzad et al.\ (2025)$^{\dagger}$ & CC BY 4.0 \\
Electron microscopy & M.-C.~Gubler$^{\ast}$ & CC BY 2.0 & Morphometric Analysis & Halilovic et al.\ (2019)$^{\ast}$ & CC BY 4.0 \\
Immunohistochemistry & Shen et al.\ (2018)$^{\ast}$ & CC BY 3.0 & Target Localization & Emmanuelm$^{\ast}$ & CC BY 3.0 \\
Immunofluorescence & Emmanuelm$^{\ast}$ & CC BY 3.0 & Differential Diagnosis & E.~Uthman$^{\ast}$ & CC BY 2.0 \\
Polarized-light microscopy & E.~Uthman$^{\ast}$ & CC BY 2.0 & Biomarker Interpretation & \"Ohlschlegel et al.\ (2013)$^{\dagger}$ & CC BY 2.0 \\
In situ hybridization & Halilovic et al.\ (2019)$^{\ast}$ & CC BY 4.0 & Integrated Diagnosis & E.~Uthman$^{\ast\ddagger}$ & CC BY 2.0 \\
 &  &  & Intraoperative Assessment & Tanaka et al.\ (2020)$^{\dagger}$ & CC BY 4.0 \\
 &  &  & Therapeutic Eligibility & Shen et al.\ (2018)$^{\ast}$ & CC BY 3.0 \\
\bottomrule
\end{tabular}
\caption{Sources and licences of the example images that require attribution; the remaining example images are in the public domain or released under CC0. $^{\ast}$Obtained via
Wikimedia Commons. $^{\dagger}$Cropped from the original image. $^{\ddagger}$Two files, \textit{Gastric Amyloidosis (Congo Red Stain)} and
\textit{Gastric Amyloidosis (Congo Red Stain, Crossed Polarizers)}, resized to the same height and placed side by side. Journal sources: Orphanet J
Rare Dis 5:30 (Germain 2010; images by M.-C.~Gubler); Oncotarget 9(2):2468--2474 (Shen et al.\ 2018); Sci Rep 9:11679 (Halilovic et al.\ 2019; images adapted by M.~H\"aggstr\"om); Pathol Oncol
Res, doi:10.1007/s12253-020-00822-2 (Tanaka et al.\ 2020); Cureus,
doi:10.7759/cureus.72412 (Safdar et al.\ 2024) and doi:10.7759/cureus.92802
(Shahzad et al.\ 2025); BMC Clin Pathol, doi:10.1186/1472-6890-13-13
(\"Ohlschlegel et al.\ 2013).}
\label{tab:image_credits}
\end{table*}

\begin{table*}[t]
\centering
\small
\linespread{1.1}\selectfont
\setlength{\tabcolsep}{4.5pt}
\renewcommand{\arraystretch}{1.2}
\begin{tabular}{>{\raggedright\arraybackslash}m{0.085\textwidth}
                >{\raggedright\arraybackslash}m{0.115\textwidth}
                >{\centering\arraybackslash}m{0.135\textwidth}
                >{\raggedright\arraybackslash}m{0.415\textwidth}
                >{\raggedright\arraybackslash}m{0.165\textwidth}}
\toprule
\textbf{Family} & \textbf{Task} & \textbf{Image} &
\textbf{Question} & \textbf{Answer} \\
\midrule
\addlinespace[3pt]
Perception & Modality Recognition &
\includegraphics[width=0.125\textwidth,height=0.075\textheight,keepaspectratio]{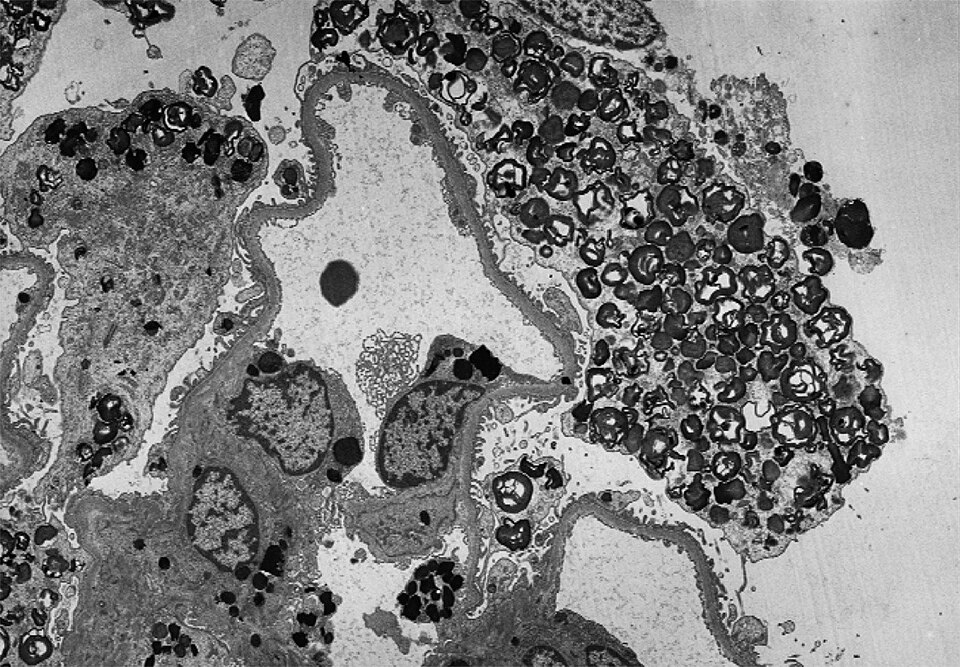} &
Which imaging technique was used to produce this kidney image?
\par\vspace{2.5pt}
\textit{A.} Light microscopy with silver stain\par
\textit{B.} Transmission electron microscopy\par
\textit{C.} Scanning electron microscopy\par
\textit{D.} Immunofluorescence microscopy &
\textbf{B.} Transmission electron microscopy \\
\addlinespace[9pt]
& Entity/Tissue Recognition &
\includegraphics[width=0.125\textwidth,height=0.075\textheight,keepaspectratio]{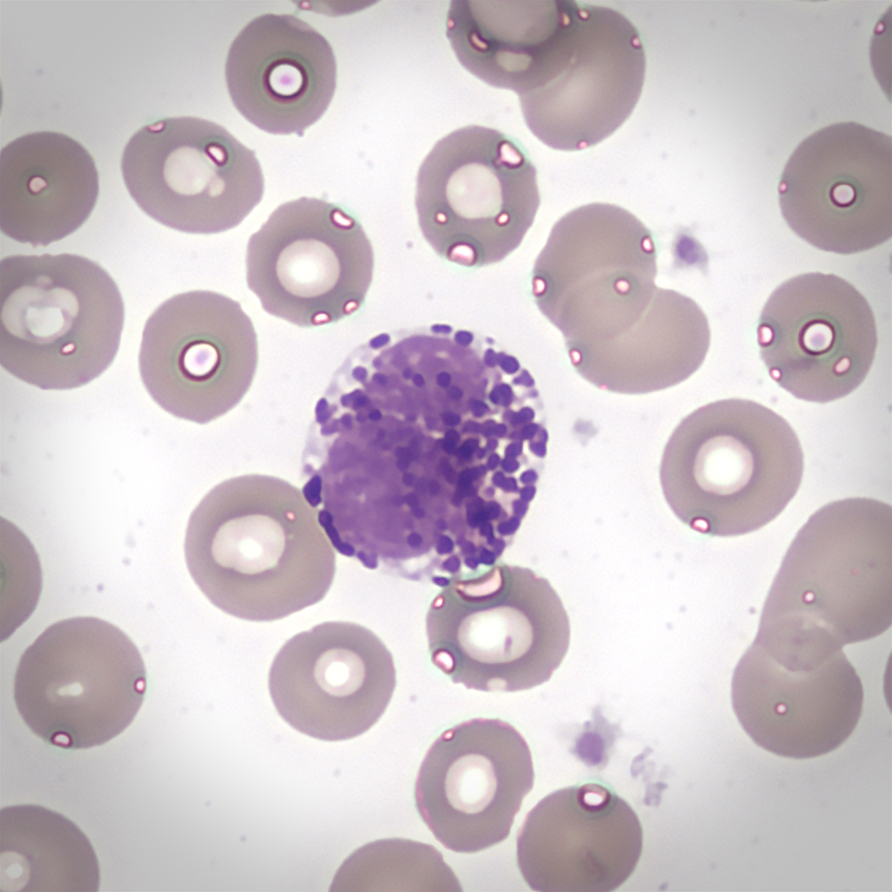} &
Which cell type is shown in this blood-smear field?
\par\vspace{2.5pt}
\textit{A.} Basophil\par
\textit{B.} Neutrophil\par
\textit{C.} Eosinophil\par
\textit{D.} Mast cell &
\textbf{A.} Basophil \\
\addlinespace[9pt]
& Morphologic Finding &
\includegraphics[width=0.125\textwidth,height=0.075\textheight,keepaspectratio]{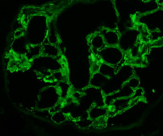} &
Which immunofluorescence pattern best describes the glomerular IgG deposits
shown?
\par\vspace{2.5pt}
\textit{A.} Smooth linear\par
\textit{B.} Smudgy\par
\textit{C.} Coarse granular\par
\textit{D.} No specific glomerular staining &
\textbf{C.} Coarse granular \\
\addlinespace[9pt]
& Morphometric Analysis &
\includegraphics[width=0.125\textwidth,height=0.075\textheight,keepaspectratio]{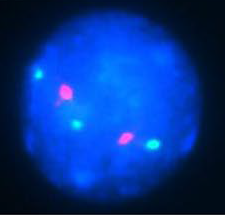} &
Red signals denote HER2 and green signals denote CEP17. Which signal count is
present in this tumor cell?
\par\vspace{2.5pt}
\textit{A.} 3 HER2 signals and 2 CEP17 signals\par
\textit{B.} 2 HER2 signals and 3 CEP17 signals\par
\textit{C.} 1 HER2 signal and 2 CEP17 signals\par
\textit{D.} 2 HER2 signals and 2 CEP17 signals &
\textbf{B.} 2 HER2 signals and 3 CEP17 signals \\
\addlinespace[9pt]
& Target Localization &
\includegraphics[width=0.125\textwidth,height=0.075\textheight,keepaspectratio]{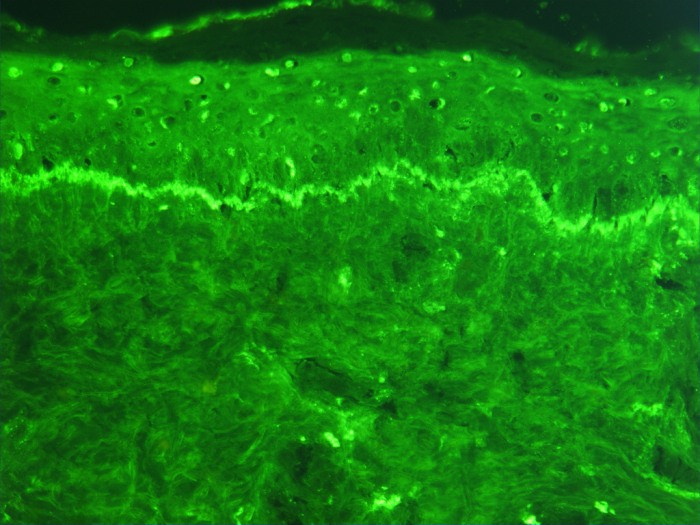} &
In this direct immunofluorescence image of skin, the bright granular signal is
localized to which anatomic structures?
\par\vspace{2.5pt}
\textit{A.} Dermoepidermal junction\par
\textit{B.} Superficial small vessels\par
\textit{C.} Intercellular spaces of the epidermis\par
\textit{D.} Eccrine coils &
\textbf{A.} Dermoepidermal junction \\
\addlinespace[3pt]
\bottomrule
\end{tabular}
\caption{Illustrative closed-ended items (not part of the benchmark) for the 15
pathology tasks: Perception.}
\label{tab:task_examples}
\end{table*}

\begin{table*}[t]
\centering
\small
\linespread{1.1}\selectfont
\setlength{\tabcolsep}{4.5pt}
\renewcommand{\arraystretch}{1.2}
\begin{tabular}{>{\raggedright\arraybackslash}m{0.085\textwidth}
                >{\raggedright\arraybackslash}m{0.115\textwidth}
                >{\centering\arraybackslash}m{0.135\textwidth}
                >{\raggedright\arraybackslash}m{0.415\textwidth}
                >{\raggedright\arraybackslash}m{0.165\textwidth}}
\toprule
\textbf{Family} & \textbf{Task} & \textbf{Image} &
\textbf{Question} & \textbf{Answer} \\
\midrule
\addlinespace[3pt]
Diagnosis & Ancillary Workup &
\includegraphics[width=0.125\textwidth,height=0.075\textheight,keepaspectratio]{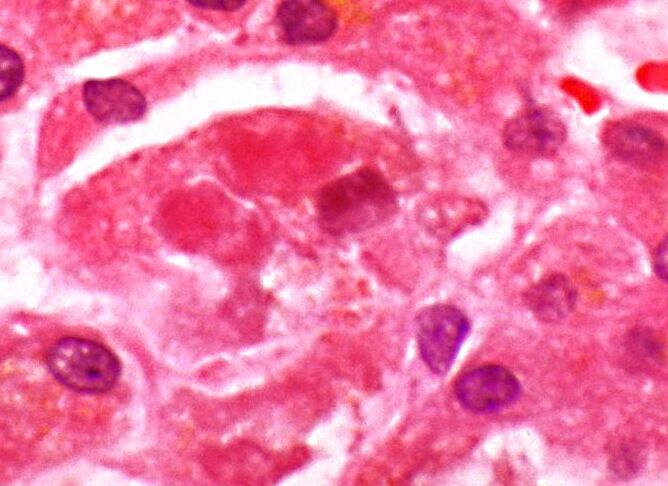} &
This liver biopsy contains cytoplasmic inclusions. Which additional ancillary
study would best characterize them?
\par\vspace{2.5pt}
\textit{A.} Perls iron stain\par
\textit{B.} Reticulin stain\par
\textit{C.} Rhodanine copper stain\par
\textit{D.} p62 immunohistochemistry &
\textbf{D.} p62 immunohistochemistry \\
\addlinespace[9pt]
& Differential Diagnosis &
\includegraphics[width=0.125\textwidth,height=0.075\textheight,keepaspectratio]{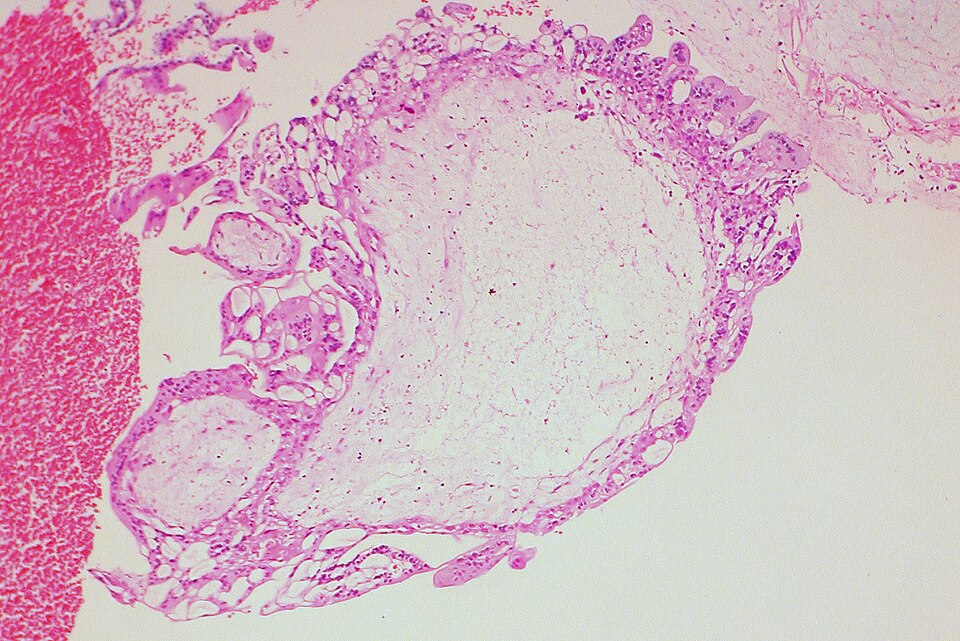} &
In this early-gestation tissue, which malignant entity is the closest mimic of
the atypical trophoblastic proliferation shown and therefore must be excluded? &
Choriocarcinoma \\
\addlinespace[9pt]
& Biomarker Interpretation &
\includegraphics[width=0.125\textwidth,height=0.075\textheight,keepaspectratio]{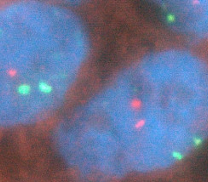} &
Based on the signal pattern in this image, what is the HER2 amplification
status? &
HER2 non-amplified \\
\addlinespace[9pt]
& Diagnostic Classification &
\includegraphics[width=0.125\textwidth,height=0.075\textheight,keepaspectratio]{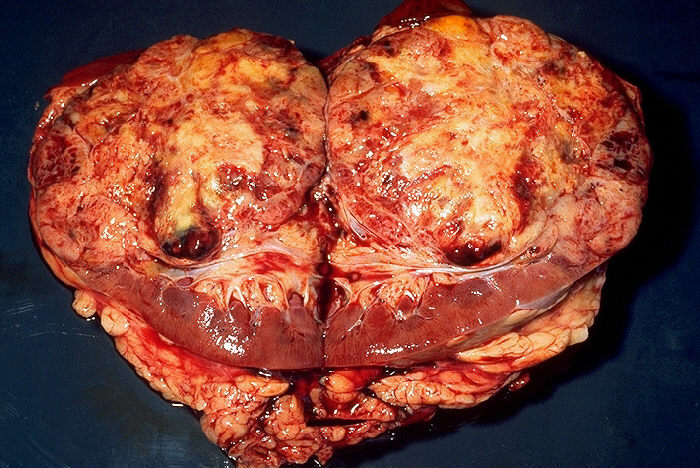} &
A gross pathology image shows a bisected kidney specimen. Which diagnosis best
fits the lesion shown? &
Renal cell carcinoma \\
\addlinespace[9pt]
& Histological Grading &
\includegraphics[width=0.125\textwidth,height=0.075\textheight,keepaspectratio]{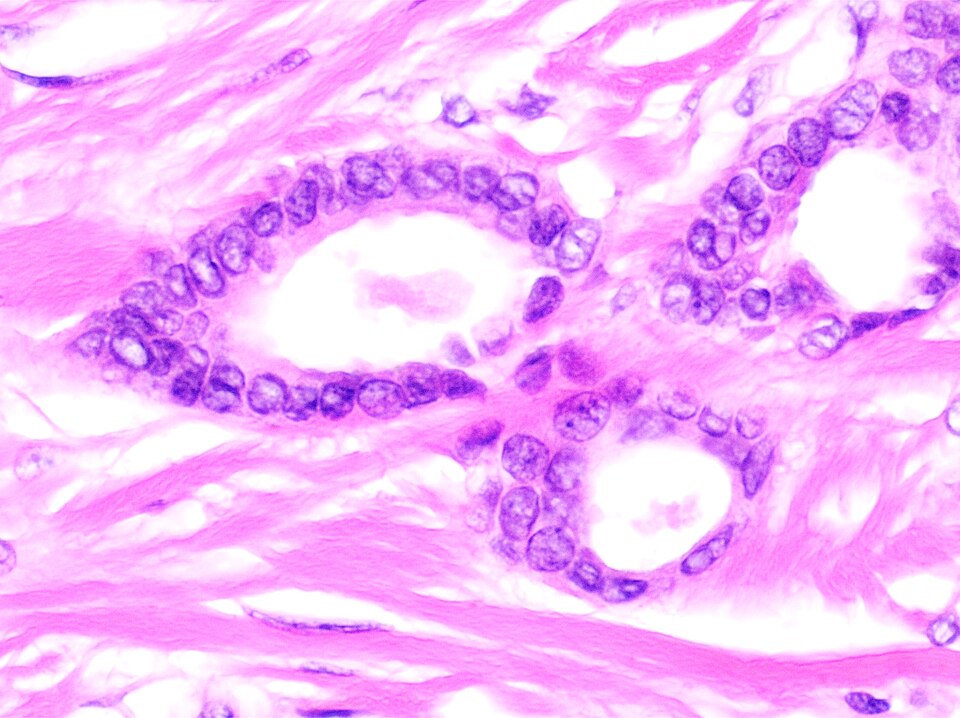} &
On this breast light microscopy image, which histologic differentiation grade
category is illustrated?
\par\vspace{2.5pt}
\textit{A.} Grade 2 (moderately differentiated)\par
\textit{B.} Grade 3 (poorly differentiated)\par
\textit{C.} Grade 1 (well-differentiated)\par
\textit{D.} Cannot be graded because this field contains only stroma &
\textbf{C.} Grade 1 (well-differentiated) \\
\addlinespace[9pt]
& Integrated Diagnosis &
\includegraphics[width=0.125\textwidth,height=0.075\textheight,keepaspectratio]{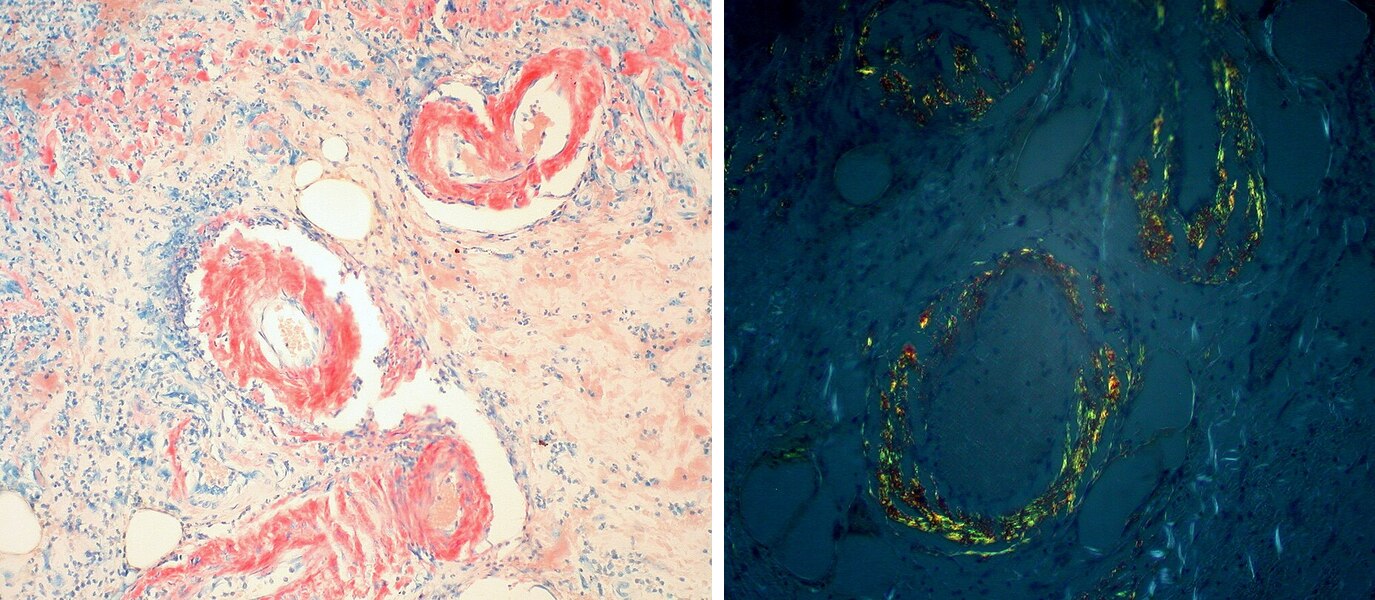} &
What is the integrated diagnosis combining morphology and ancillary evidence? &
Amyloidosis \\
\addlinespace[3pt]
\bottomrule
\end{tabular}
\caption{Illustrative open- and closed-ended items (not part of the benchmark)
for the 15 pathology tasks: Diagnosis.}
\label{tab:task_examples_diagnosis}
\end{table*}

\begin{table*}[t]
\centering
\small
\linespread{1.1}\selectfont
\setlength{\tabcolsep}{4.5pt}
\renewcommand{\arraystretch}{1.2}
\begin{tabular}{>{\raggedright\arraybackslash}m{0.085\textwidth}
                >{\raggedright\arraybackslash}m{0.115\textwidth}
                >{\centering\arraybackslash}m{0.135\textwidth}
                >{\raggedright\arraybackslash}m{0.415\textwidth}
                >{\raggedright\arraybackslash}m{0.165\textwidth}}
\toprule
\textbf{Family} & \textbf{Task} & \textbf{Image} &
\textbf{Question} & \textbf{Answer} \\
\midrule
\addlinespace[3pt]
Clinical Decision Support & Reflex Testing &
\includegraphics[width=0.125\textwidth,height=0.075\textheight,keepaspectratio]{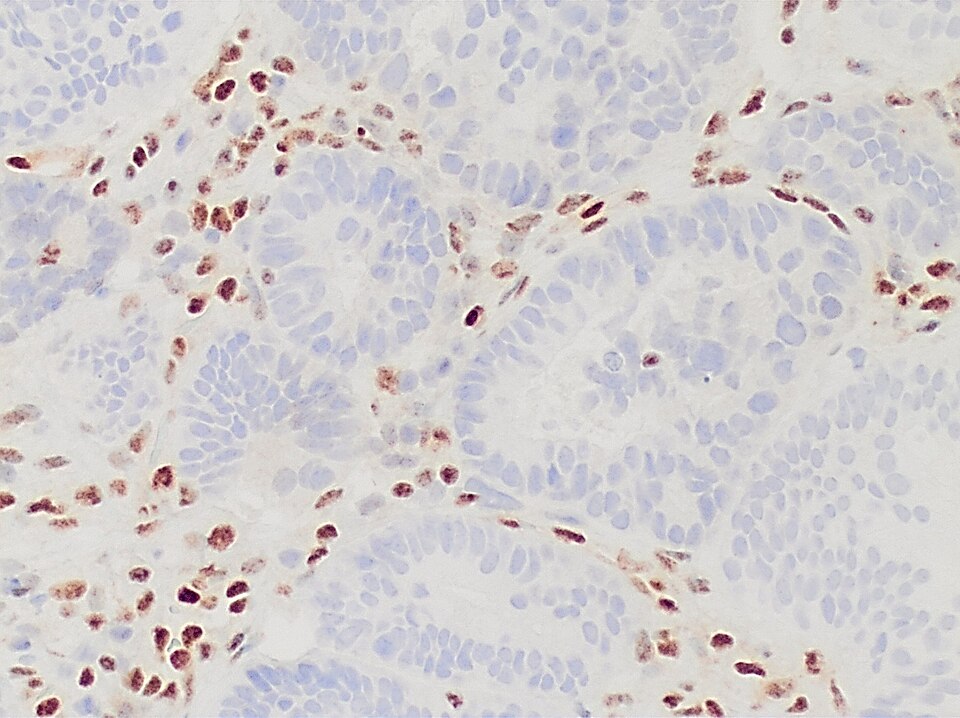} &
An endometrioid adenocarcinoma of the endometrium is evaluated by MLH1
immunohistochemistry. Based on the staining pattern shown, which reflex
testing is indicated?
\par\vspace{2.5pt}
\textit{A.} Report intact mismatch repair protein expression and recommend no further testing\par
\textit{B.} Refer directly for germline mismatch repair gene sequencing\par
\textit{C.} Repeat the immunohistochemical stain because internal positive controls are absent\par
\textit{D.} Perform MLH1 promoter methylation testing &
\textbf{D.} MLH1 promoter methylation testing \\
\addlinespace[9pt]
& Risk Stratification &
\includegraphics[width=0.125\textwidth,height=0.075\textheight,keepaspectratio]{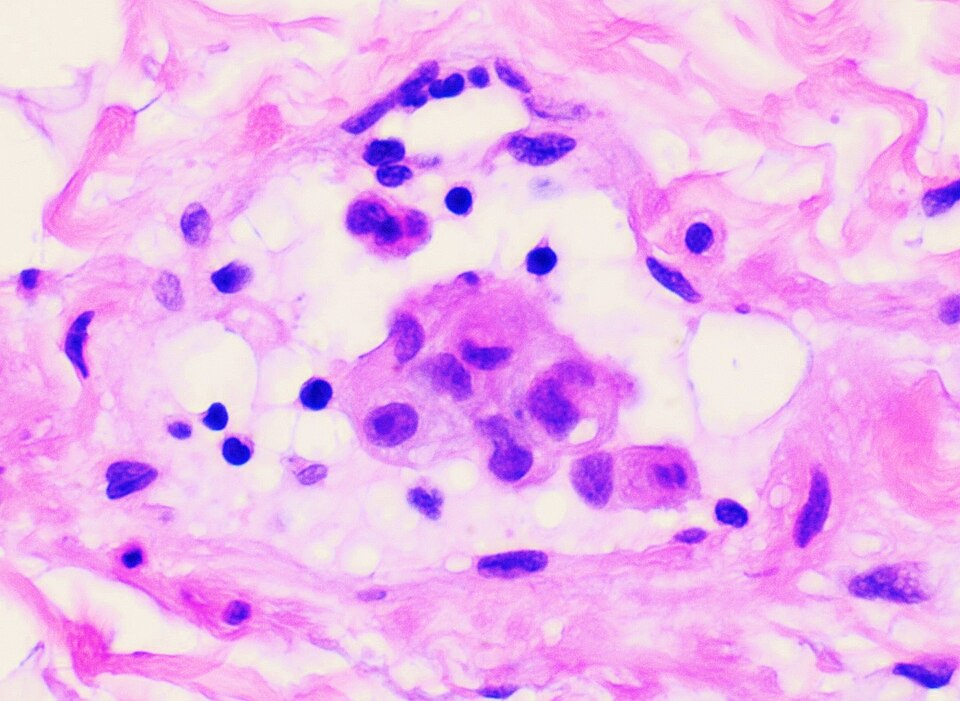} &
In this H\&E section from an invasive breast carcinoma, which
risk-related interpretation is supported by the finding shown?
\par\vspace{2.5pt}
\textit{A.} Tumor confined to ducts, with no added risk of nodal metastasis\par
\textit{B.} Extensive tumor necrosis, associated with a higher histologic grade\par
\textit{C.} Perineural invasion, associated with a higher risk of locoregional recurrence\par
\textit{D.} Lymphovascular invasion, associated with a higher risk of nodal metastasis &
\textbf{D.} Lymphovascular invasion, associated with a higher risk of nodal
metastasis \\
\addlinespace[9pt]
& Intraoperative Assessment &
\includegraphics[width=0.125\textwidth,height=0.075\textheight,keepaspectratio]{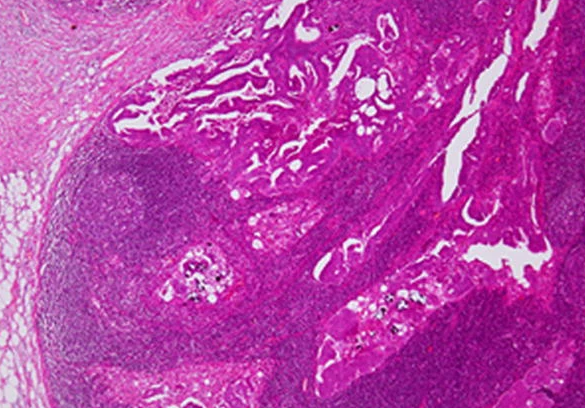} &
In this low-power frozen section of a sentinel lymph node from a patient with
endometrial carcinoma, what should be reported intraoperatively?
\par\vspace{2.5pt}
\textit{A.} Negative for metastatic carcinoma\par
\textit{B.} Reactive lymphoid hyperplasia only\par
\textit{C.} Deferred to permanent sections because the tissue is uninterpretable\par
\textit{D.} Positive for metastatic carcinoma &
\textbf{D.} Positive for metastatic carcinoma \\
\addlinespace[9pt]
& Therapeutic Eligibility &
\includegraphics[width=0.125\textwidth,height=0.075\textheight,keepaspectratio]{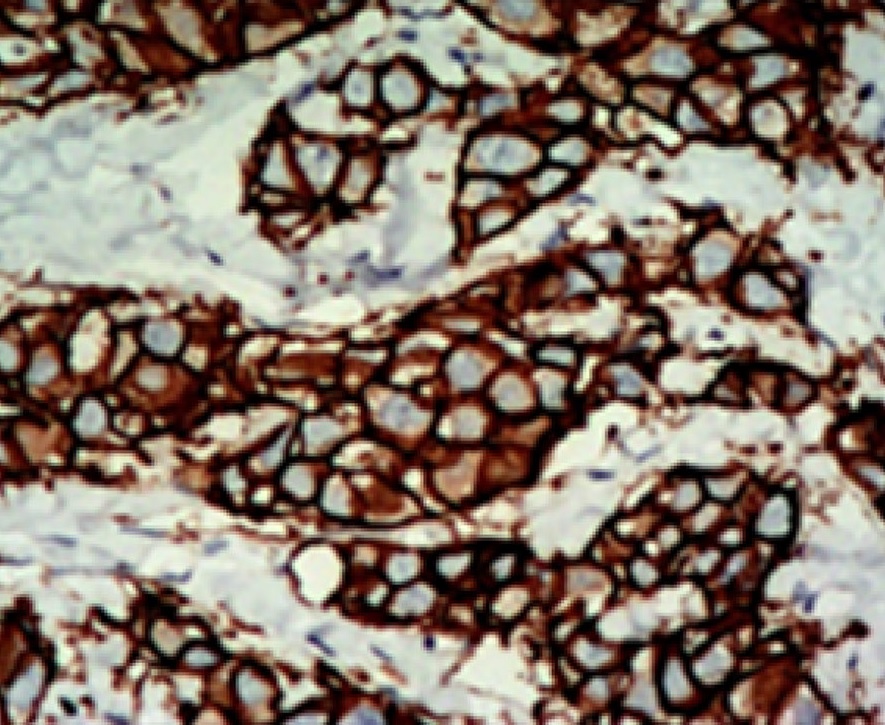} &
An invasive breast carcinoma is evaluated by HER2 immunohistochemistry. Based
on the membranous staining pattern shown, which treatment-related
interpretation is appropriate?
\par\vspace{2.5pt}
\textit{A.} HER2-positive (IHC 3+), meeting the biomarker criterion for HER2-directed therapy without reflex ISH\par
\textit{B.} HER2-equivocal (IHC 2+), requiring reflex ISH before biomarker classification\par
\textit{C.} HER2-negative (IHC 0 or 1+), not meeting the HER2-positive biomarker criterion\par
\textit{D.} Uninterpretable because internal controls are absent &
\textbf{A.} HER2-positive (IHC 3+), meeting the biomarker criterion for
HER2-directed therapy without reflex ISH \\
\addlinespace[3pt]
\bottomrule
\end{tabular}
\caption{Illustrative closed-ended items (not part of the benchmark) for the 15
pathology tasks: Clinical Decision Support.}
\label{tab:task_examples_cds}
\end{table*}

\subsection{Source Bank and Preprocessing}
\label{app:data_preprocessing}

We first collected 272 professional pathology textbooks and reference volumes,
supplemented with material from authoritative pathology websites and scientific
articles. For PDF sources, MinerU was used to recover page layouts and extract
figures, captions, and surrounding text while preserving their document-level
associations. Rule-based prescreening then excluded books containing only
black-and-white illustrations, except for intrinsically grayscale modalities
such as EM, and removed pages whose figures were too small, blurred, severely
compressed, incomplete, or otherwise unsuitable for reliable visual
interpretation. Extracted figures were retained
only when they could be unambiguously linked to a local caption and source
locator. After preprocessing, the source bank comprised approximately 150,000
traceable image--caption pairs.

\FloatBarrier
\section{PathVQALoop Details}
\label{app:pathvqaloop_details}

\subsection{Workflow and Agent Roles}
\label{app:loop_overview}

PathVQALoop comprises six role-specific stages connected through shared task
specifications, candidate records, audit findings, and provenance information.
Its central mechanism is to convert audit findings into updates of subsequent
construction and to re-examine candidates within the inferred affected scope,
rather than using quality assessment only for item-level filtering.

GPT-5.4 serves as the backbone LLM for the construction agents.
Gemini-3-Flash and Claude-Opus-4.6 independently perform candidate-level
quality assessment, and GPT-5.4 adjudicates all disagreements. Agent roles are
distinguished by their instructions, accessible evidence, and structured
outputs. Each candidate retains its source locator, proposed labels, generated
content, audit decisions, and revision history, providing the trace used during
the reflection stage.

\subsection{Coverage-Guided Retrieval and Generation}
\label{app:agent_generation}

Coverage is controlled marginally: each of the 15 tasks and 11 modalities has a
target of at least 200 accepted questions, without imposing a minimum on every
task--modality intersection. Task definitions specify the requested endpoint,
whereas modality focus profiles specify the relevant evidence objects and
native visual readouts. The Task Specification Agent converts these two sources
into task- and modality-aware retrieval cues over captions and contextual text.
The resulting task--modality target guides candidate discovery but does not
determine the final labels.

The Retrieval \& Screening Agent jointly examines each retrieved image,
caption, and retained context to determine whether the record can support a
valid image-grounded question under one of the task definitions. It records the
supported endpoint and primary modality or excludes the record with a stated
reason. When an input contains more than one pathology examination, the primary
modality is the examination whose visual evidence most directly supports the
requested endpoint. Thus, retrieval targets serve as search hypotheses, while
task and modality labels are assigned from the screened evidence.

Closed-ended questions require four semantically matched answer choices with a
unique keyed answer.

\subsection{Evolving Quality Gates and Cross-Model Adjudication}
\label{app:gates_feedback}

The quality-control catalog was not fixed at initialization. Failure patterns
identified through automated and human audits led to new checks or refinements
of existing ones, and the final catalog comprised 21 logical checks distributed
across model calls and deterministic procedures. The audit prompt is populated
with the versioned gates applicable to the current candidate and construction
round. Table~\ref{tab:gate_evolution}
shows representative differences between the initial and final audit prompts;
all three initial criteria are retained in more specific forms, marked by
$\dagger$ in the final column. The
individual checks are applied only when relevant to the item format and source
configuration.

Gemini-3-Flash and Claude-Opus-4.6 apply the audit prompt independently;
GPT-5.4 receives both structured reports and adjudicates disagreements before
routing. For revision cases, the QA Generation Agent receives the prior item,
the adjudicated failed checks, and the revision instructions, after which the
item is reassessed against the complete active check set.

\begin{table*}[t]
\centering
\small
\setlength{\tabcolsep}{7pt}
\renewcommand{\arraystretch}{1.08}
\begin{tabular}{>{\raggedright\arraybackslash}p{0.44\textwidth}
                >{\raggedright\arraybackslash}p{0.50\textwidth}}
\toprule
\textbf{Initial audit prompt} & \textbf{Final audit prompt} \\
\midrule
\textbullet\ Image--question premise correspondence \newline
\textbullet\ Keyed-answer correctness \newline
\textbullet\ Caption grounding
&
\textbullet\ Structural validity and schema integrity \newline
\textbullet\ Pathology-image eligibility, resolution, and legibility \newline
\textbullet\ No embedded diagnosis names, answer keys, caption fragments, or untranslated Chinese text \newline
\textbullet\ Exact source--image and target-panel/crop correspondence$^\dagger$ \newline
\textbullet\ Complete caption and contextual grounding$^\dagger$ \newline
\textbullet\ Direct pixel support \newline
\textbullet\ Pathology correctness and answer uniqueness$^\dagger$ \newline
\textbullet\ Image dependence: the answer cannot be determined reliably without the image \newline
\textbullet\ No answer leakage in the stem or options \newline
\textbullet\ Task, modality, and endpoint alignment \newline
\textbullet\ Question-format and distractor quality \newline
\textbullet\ Additional task- or round-specific checks \newline
\textbullet\ \ldots
\\
\bottomrule
\end{tabular}
\caption{Representative evolution of PathVQALoop quality gates. $\dagger$
marks final criteria that refine an initial audit criterion.}
\label{tab:gate_evolution}
\end{table*}

For model-assessed checks, Gemini-3-Flash and
Claude-Opus-4.6 independently return judgments, rationales, and a proposed
route for each candidate; every disagreement is adjudicated by GPT-5.4.
Image-eligibility checks reject answer-revealing overlays and untranslated
Chinese text while allowing non-semantic panel markers and modality-native
grayscale images.
Image-necessity auditing assesses whether the question
remains answerable when visual evidence is withheld, while leakage auditing
examines whether the stem or answer choices disclose the reference answer.
Candidates with unsupported evidence or an incorrect answer are rejected.
Repairable cases receive explicit revision instructions and are modified by the
QA Generation Agent, after which they are reassessed against the complete
current set of applicable checks. When an audit exposes a previously unmodeled
failure pattern, the relevant check is added or refined and candidates within
the inferred affected scope are retrospectively re-audited.

\subsection{Feedback, Checkpoint Audits, and Finalization}
\label{app:human_qc}

The Error Analysis Agent records the item-level causes of automatically
rejected and revision cases. These records and human-review findings are
consolidated into a unified Error List, from which recurring failure patterns
and their matched cases are summarized. Candidate provenance is
used to retrieve the component version associated with each recorded error.
The reflection stage examines one component at a time, comparing the Error List
with the relevant prompt fragment, quality gate, or implementation-code segment.
A component with no supported association returns an empty match. A supported
match is passed to a separate update call, and the proposed change is assessed
in an independent validation call using the matched errors before adoption.
After validation, a scope-estimation call uses provenance records to identify
the affected candidates and the appropriate re-entry stage. The procedure
continues across components until the supported source is localized. Candidates
within the estimated affected scope, including previously accepted items, are
then returned to the relevant construction stage and pass through Stage~4 again.

Reviewers audit a stratified sample at each 500-question \emph{Accepted Candidates}
milestone, while a pathology expert independently audits another sample at each
2,000-question milestone. Each checkpoint contains 130 items: five from each
of the 15 tasks and another five from each of the 11 modalities, with no overlap
between the task- and modality-stratified subsets within that checkpoint.
Across construction, 28 reviewer checkpoints and seven pathology-expert
checkpoints were completed, corresponding to 3,640 reviewer and 910 expert
audit instances. Checkpoint outcomes reflect the pool at the time of review;
later gate updates and retrospective re-audits could revise or remove previously
accepted candidates.

Approximately 12,000 candidates remained in the pre-finalization pool after
iterative screening, auditing, and revision. Post-processing, duplicate control,
and task--modality balancing yielded the final set of 8,386 questions. The loop
proceeded until every marginal task and modality contained at least 200
accepted questions and the latest periodic stratified audit contained no
observed error.

\section{Evaluation Details}
\label{app:evaluation_details}

\subsection{Systems and Inference}
\label{app:systems_inference}

The evaluation comprises 11 MLLMs and three medical agents spanning
closed-source general-purpose, open-source general-purpose, medical, and
pathology-specific systems. Closed-source systems are accessed through APIs,
and locally executed model components run on NVIDIA A100 GPUs.
Patho-AgenticRAG is a constrained reproduction because its original retrieval
knowledge base is unavailable. Each system is evaluated using its default
inference settings. Images whose width or height exceeds 2,048 pixels are
resized proportionally so that the longer side is 2,048 pixels; smaller images
are left unchanged.

\paragraph{Model-answer prompts.}
Standalone MLLMs use the format-specific templates below, with the pathology
image attached to the corresponding user message. The prompts contain no
source caption, reference answer, scoring rule, modality label, or task label.

\begin{OmniPromptBlock}
\noindent\textbf{Closed-ended items.}\par
\begin{lstlisting}[style=omniprompt]
SYSTEM:
You are an expert pathologist. Answer the multiple-choice question about the shown pathology image. Think briefly, then end your reply with 'Answer: X' where X is one of A, B, C, D.

USER:
Question: {question}
A. {option_A}
B. {option_B}
C. {option_C}
D. {option_D}
End with 'Answer: X'.
\end{lstlisting}
\end{OmniPromptBlock}

\begin{OmniPromptBlock}
\noindent\textbf{Open-ended items.}\par
\begin{lstlisting}[style=omniprompt]
SYSTEM:
You are an expert pathologist. Look at the pathology image and answer the open-ended question concisely. Give only the specific finding, diagnosis, structure, stain, marker result, or short description asked for. Do not add caveats.

USER:
{question}
\end{lstlisting}
\end{OmniPromptBlock}

Table~\ref{tab:public_model_sources} lists the public model-weight or code
repositories used for the evaluated non-proprietary systems.

\begin{table*}[t]
\centering
\small
\setlength{\tabcolsep}{6pt}
\renewcommand{\arraystretch}{1.08}
\begin{tabular}{>{\raggedright\arraybackslash}p{0.27\textwidth}
                >{\raggedright\arraybackslash}p{0.67\textwidth}}
\toprule
\textbf{System} & \textbf{Official public resource} \\
\midrule
Qwen3.5-9B & \url{https://huggingface.co/Qwen/Qwen3.5-9B} \\
Qwen3.5-35B-A3B & \url{https://huggingface.co/Qwen/Qwen3.5-35B-A3B} \\
Qwen3.5-122B-A10B & \url{https://huggingface.co/Qwen/Qwen3.5-122B-A10B} \\
LingShu-32B & \url{https://huggingface.co/lingshu-medical-mllm/Lingshu-32B} \\
MedGemma-27B & \url{https://huggingface.co/google/medgemma-27b-it} \\
MedAgent-Pro & \url{https://github.com/jinlab-imvr/MedAgent-Pro} \\
MMedAgent & \url{https://github.com/Wangyixinxin/MMedAgent} \\
Patho-R1-7B & \url{https://huggingface.co/WenchuanZhang/Patho-R1-7B} \\
PathGen-LLaVA & \url{https://huggingface.co/jamessyx/PathGen-LLaVA} \\
Quilt-LLaVA & \url{https://huggingface.co/wisdomik/Quilt-Llava-v1.5-7b} \\
Patho-AgenticRAG & \url{https://github.com/Wenchuan-Zhang/Patho-AgenticRAG} \\
\bottomrule
\end{tabular}
\caption{Public resources for the evaluated non-proprietary systems.}
\label{tab:public_model_sources}
\end{table*}

\subsection{Scoring Protocol}
\label{app:scoring_protocol}

Closed-ended items receive binary correctness scores after final-answer
extraction. Open-ended responses are evaluated with WSI-Precision, a
claim-based metric introduced for pathology evaluation in
WSI-LLaVA~\cite{liang2025wsi}, using GPT-5.4 as the judge. Each reference answer
is decomposed into atomic claims scored as \(1\), \(0.7\), \(0.3\), or \(0\)
for fully correct, mostly correct, substantively flawed, or incorrect content,
respectively; the item score is their mean. This decomposition follows prior
fine-grained evaluation methods~\cite{min2023factscore}.
Given known judge sensitivities~\cite{thakur2025judging},
the judge model, prompt, and rubric are fixed across systems.

For example, a closed-ended response matching its keyed answer receives
\(1.0\). An open-ended response with three claims scored \(1.0\), \(0.7\), and
\(0.3\) receives an item score of \(0.67\).

Following the common-scale aggregation used in
MEGA-Bench~\cite{chen2025mega}, both item metrics lie in \([0,1]\). For a subset
with \(N_{\mathrm{c}}\) closed- and \(N_{\mathrm{o}}\) open-ended questions,
\begin{equation}
\mathrm{Combined}(\mathcal{S}) =
100\times
\frac{N_{\mathrm{c}}\,\mathrm{Acc}_{\mathrm{c}}+
N_{\mathrm{o}}\,\overline{\mathrm{WSI\mbox{-}P}_{\mathrm{o}}}}
{N_{\mathrm{c}}+N_{\mathrm{o}}},
\end{equation}
where \(\mathrm{Acc}_{\mathrm{c}}\) and
\(\overline{\mathrm{WSI\mbox{-}P}_{\mathrm{o}}}\) are the format-specific
means. This item-weighted score is applied to the full benchmark and each
modality or task subset; it is not a macro-average over formats or strata.
Format-specific results appear in
Tables~\ref{tab:closed_modality}--\ref{tab:open_task}. Aggregation uses
unrounded scores, and responses remaining invalid after three attempts receive
zero.

\subsection{Complete Quantitative Results}
\label{app:full_results}

Tables~\ref{tab:closed_modality}--\ref{tab:open_task} report format-specific
modality- and task-wise results. Bold and underlined entries denote the highest
and second-highest point estimates within each column, respectively.

\begin{table*}[t]
\centering
\small
\renewcommand{\arraystretch}{1.15}
\setlength{\tabcolsep}{1.0mm}
\begin{tabular}{l|c|*{5}{c}|*{4}{c}|c|c}
\hline\hline
\textbf{Systems} & \multicolumn{1}{c|}{\shortstack{\textbf{Gross} \\ \textbf{Morph.}}} & \multicolumn{5}{c|}{\textbf{Microscopic Morphology}} & \multicolumn{4}{c|}{\textbf{Phenotype \& Composition}} & \multicolumn{1}{c|}{\shortstack{\textbf{Molecular} \\ \textbf{Features}}} & \textbf{Overall} \\
\cline{2-2}\cline{3-7}\cline{8-11}\cline{12-12}
~ & \textbf{Gross} & \textbf{H\&E} & \textbf{Cyto.} & \textbf{Hema.} & \textbf{Frozen} & \textbf{EM} & \textbf{IHC} & \textbf{SS} & \textbf{IF} & \textbf{Pol.} & \textbf{ISH} & \\
\textit{$N$} & 166 & 1,231 & 209 & 170 & 157 & 235 & 1,003 & 421 & 219 & 133 & 315 & 4,259 \\
\hline
\multicolumn{13}{c}{\textbf{Closed-Source General-Purpose MLLMs}} \\
\hline
Gemini-3.1-Pro (2026) & \textbf{67.47} & \textbf{68.64} & \textbf{77.51} & \textbf{69.41} & \textbf{72.61} & \textbf{70.64} & \textbf{77.37} & \textbf{78.15} & \textbf{75.80} & \textbf{84.21} & \textbf{84.13} & \textbf{74.31} \\
Claude-Opus-4.8 (2026) & 59.04 & \underline{64.74} & \underline{67.94} & \underline{66.47} & \textbf{72.61} & \underline{60.85} & \underline{75.07} & \underline{67.46} & 64.84 & \underline{73.68} & \underline{78.73} & \underline{68.84} \\
GPT-5.5 (2026) & \underline{66.87} & 60.28 & 57.89 & 54.71 & \underline{71.34} & 58.30 & 71.88 & 64.37 & \underline{66.67} & 67.67 & 67.62 & 64.73 \\
\hline
\multicolumn{13}{c}{\textbf{Open-Source General-Purpose MLLMs}} \\
\hline
Qwen3.5-122B-A10B (2026) & 54.82 & 55.24 & 54.07 & 55.88 & 62.42 & 48.94 & 61.52 & 58.43 & 57.99 & 63.16 & 57.46 & 57.45 \\
Qwen3.5-35B-A3B (2026) & 56.63 & 56.05 & 54.07 & 55.29 & 61.15 & 47.23 & 60.92 & 53.44 & 56.62 & 56.39 & 57.14 & 56.66 \\
Qwen3.5-9B (2026) & 51.20 & 47.60 & 51.67 & 48.24 & 53.50 & 45.96 & 58.82 & 49.64 & 53.42 & 46.62 & 52.70 & 51.58 \\
\hline
\multicolumn{13}{c}{\textbf{Open-Source Medical MLLMs and Agents}} \\
\hline
LingShu-32B (2025) & 55.42 & 45.09 & 51.20 & 42.35 & 47.13 & 46.38 & 55.63 & 48.93 & 49.32 & 49.62 & 54.29 & 49.73 \\
MedGemma-27B (2025) & 39.16 & 39.56 & 34.45 & 38.82 & 42.68 & 33.62 & 39.58 & 36.34 & 44.75 & 30.08 & 47.30 & 39.28 \\
MedAgent-Pro (2025) & 48.80 & 44.27 & 41.15 & 45.88 & 51.59 & 41.28 & 54.64 & 45.84 & 44.75 & 39.10 & 53.33 & 47.59 \\
MMedAgent (2024) & 30.12 & 30.06 & 27.75 & 31.18 & 30.57 & 31.49 & 27.32 & 30.17 & 37.90 & 24.81 & 31.43 & 29.80 \\
\hline
\multicolumn{13}{c}{\textbf{Open-Source Pathology-Specific MLLMs and Agents}} \\
\hline
Patho-R1-7B (2025) & 46.99 & 57.03 & 55.50 & 50.00 & 57.96 & 48.51 & 60.12 & 54.39 & 56.62 & 62.41 & 56.51 & 56.42 \\
PathGen-LLaVA (2024) & 34.94 & 53.45 & 47.85 & 42.35 & 54.78 & 41.28 & 56.13 & 50.59 & 43.38 & 42.11 & 53.33 & 50.86 \\
Quilt-LLaVA (2023) & 32.53 & 35.26 & 31.58 & 29.41 & 41.40 & 29.79 & 32.60 & 29.22 & 28.77 & 32.33 & 41.90 & 33.51 \\
Patho-AgenticRAG (2025) & 41.57 & 47.93 & 48.33 & 42.94 & 47.13 & 41.28 & 53.24 & 44.89 & 46.12 & 42.86 & 50.79 & 48.02 \\
\hline\hline
\end{tabular}
\caption{Closed-ended accuracy (\%) by pathology modality. Gross Morph.,
H\&E, Cyto., Hema., EM, IHC, SS, IF, Pol., and ISH denote Gross Morphology,
hematoxylin and eosin, cytomorphology, hematology cytomorphology, electron
microscopy, immunohistochemistry, special stains, immunofluorescence,
polarized-light microscopy, and in situ hybridization, respectively.}
\label{tab:closed_modality}
\end{table*}

\begin{table*}[t]
\centering
\small
\renewcommand{\arraystretch}{1.15}
\setlength{\tabcolsep}{1.0mm}
\begin{tabular}{l|c|*{5}{c}|*{4}{c}|c|c}
\hline\hline
\textbf{Systems} & \multicolumn{1}{c|}{\shortstack{\textbf{Gross} \\ \textbf{Morph.}}} & \multicolumn{5}{c|}{\textbf{Microscopic Morphology}} & \multicolumn{4}{c|}{\textbf{Phenotype \& Composition}} & \multicolumn{1}{c|}{\shortstack{\textbf{Molecular} \\ \textbf{Features}}} & \textbf{Overall} \\
\cline{2-2}\cline{3-7}\cline{8-11}\cline{12-12}
~ & \textbf{Gross} & \textbf{H\&E} & \textbf{Cyto.} & \textbf{Hema.} & \textbf{Frozen} & \textbf{EM} & \textbf{IHC} & \textbf{SS} & \textbf{IF} & \textbf{Pol.} & \textbf{ISH} & \\
\textit{$N$} & 128 & 956 & 183 & 117 & 244 & 400 & 1,103 & 524 & 137 & 152 & 183 & 4,127 \\
\hline
\multicolumn{13}{c}{\textbf{Closed-Source General-Purpose MLLMs}} \\
\hline
Gemini-3.1-Pro (2026) & 33.79 & \underline{41.81} & \textbf{38.45} & \underline{35.19} & 39.62 & \textbf{37.26} & 40.77 & \underline{37.30} & 51.35 & 63.89 & \underline{56.14} & \textbf{41.57} \\
Claude-Opus-4.8 (2026) & \textbf{43.53} & \textbf{42.38} & 33.94 & \textbf{35.98} & 39.88 & \underline{36.52} & \textbf{44.36} & 26.18 & 47.79 & \textbf{66.43} & \textbf{58.97} & \underline{41.42} \\
GPT-5.5 (2026) & 40.08 & 34.77 & 26.76 & 32.30 & 39.74 & 28.71 & 37.57 & 26.54 & 51.64 & 55.89 & 50.70 & 35.97 \\
\hline
\multicolumn{13}{c}{\textbf{Open-Source General-Purpose MLLMs}} \\
\hline
Qwen3.5-122B-A10B (2026) & 35.85 & 34.92 & 32.05 & 31.12 & \underline{42.61} & 27.27 & 41.83 & 27.97 & 47.53 & 59.85 & 53.40 & 37.55 \\
Qwen3.5-35B-A3B (2026) & \underline{41.70} & 35.15 & 30.30 & 32.48 & 36.04 & 27.45 & 40.75 & 24.08 & 47.51 & 56.21 & 47.21 & 36.18 \\
Qwen3.5-9B (2026) & 30.60 & 27.51 & 24.18 & 22.52 & 38.41 & 19.87 & 33.59 & 17.46 & 34.05 & 48.79 & 36.42 & 28.97 \\
\hline
\multicolumn{13}{c}{\textbf{Open-Source Medical MLLMs and Agents}} \\
\hline
LingShu-32B (2025) & 25.62 & 26.52 & 23.91 & 17.51 & 24.50 & 22.68 & 29.26 & 13.99 & 44.34 & 51.88 & 39.64 & 26.88 \\
MedGemma-27B (2025) & 25.16 & 21.30 & 16.45 & 19.99 & 30.73 & 14.63 & 21.46 & 8.61 & 38.98 & 47.29 & 29.23 & 21.41 \\
MedAgent-Pro (2025) & 30.99 & 31.61 & 25.06 & 30.09 & 40.79 & 30.82 & 35.89 & 18.66 & \underline{52.99} & 50.90 & 43.18 & 33.16 \\
MMedAgent (2024) & 21.42 & 21.30 & 13.56 & 13.73 & 24.77 & 11.73 & 23.04 & 8.87 & 25.61 & 40.20 & 29.69 & 20.12 \\
\hline
\multicolumn{13}{c}{\textbf{Open-Source Pathology-Specific MLLMs and Agents}} \\
\hline
Patho-R1-7B (2025) & 32.38 & 39.23 & \underline{35.91} & 26.17 & \textbf{46.78} & 29.87 & \underline{41.91} & \textbf{41.09} & \textbf{53.53} & \underline{64.77} & 45.25 & 40.67 \\
PathGen-LLaVA (2024) & 14.30 & 31.02 & 25.31 & 18.52 & 37.85 & 19.25 & 32.36 & 20.34 & 29.94 & 52.60 & 29.71 & 28.86 \\
Quilt-LLaVA (2023) & 9.65 & 15.39 & 13.28 & 12.20 & 25.69 & 8.75 & 17.39 & 9.27 & 15.83 & 32.37 & 20.65 & 15.62 \\
Patho-AgenticRAG (2025) & 16.32 & 20.67 & 21.01 & 11.77 & 32.56 & 17.59 & 25.59 & 18.51 & 32.41 & 40.59 & 28.37 & 23.21 \\
\hline\hline
\end{tabular}
\caption{Open-ended WSI-Precision (\%) by pathology modality. Gross Morph.,
H\&E, Cyto., Hema., EM, IHC, SS, IF, Pol., and ISH denote Gross Morphology,
hematoxylin and eosin, cytomorphology, hematology cytomorphology, electron
microscopy, immunohistochemistry, special stains, immunofluorescence,
polarized-light microscopy, and in situ hybridization, respectively.}
\label{tab:open_modality}
\end{table*}

\begin{table*}[t]
\centering
\small
\renewcommand{\arraystretch}{1.18}
\setlength{\tabcolsep}{0.62mm}
\begin{tabular}{@{}l|*{5}{c}|*{6}{c}|*{4}{c}|c@{}}
\hline\hline
\textbf{Systems} & \multicolumn{5}{c|}{\textbf{Perception}} & \multicolumn{6}{c|}{\textbf{Diagnosis}} & \multicolumn{4}{c|}{\textbf{Clinical Decision Support}} & \textbf{Overall} \\
\cline{2-6}\cline{7-12}\cline{13-16}
 & \textbf{MR} & \textbf{ETR} & \textbf{MF} & \textbf{TL} & \textbf{MA} & \textbf{DC} & \textbf{ID} & \textbf{DD} & \textbf{HG} & \textbf{BI} & \textbf{AW} & \textbf{RS} & \textbf{IA} & \textbf{TE} & \textbf{RT} &  \\
\textit{$N$} & 242 & 552 & 709 & 346 & 217 & 232 & 380 & 290 & 150 & 365 & 105 & 307 & 131 & 113 & 120 & 4,259 \\
\hline
\multicolumn{17}{c}{\textbf{Closed-Source General-Purpose MLLMs}} \\
\hline
Gemini-3.1-Pro (2026) & \textbf{85.12} & \textbf{74.46} & \textbf{82.65} & \textbf{80.92} & \underline{65.44} & \textbf{64.22} & \textbf{63.68} & \textbf{67.93} & \textbf{69.33} & \textbf{80.55} & \textbf{69.52} & \textbf{75.24} & 48.09 & \underline{82.30} & 78.33 & \textbf{74.31} \\
Claude-Opus-4.8 (2026) & \underline{80.17} & \underline{63.04} & \underline{72.50} & \underline{71.68} & \textbf{67.28} & \underline{56.47} & \underline{57.37} & 62.76 & \underline{64.00} & \underline{73.70} & \underline{66.67} & \underline{71.34} & \textbf{64.12} & \textbf{89.38} & \textbf{93.33} & \underline{68.84} \\
GPT-5.5 (2026) & 72.73 & 57.25 & 71.09 & 71.10 & 57.60 & 52.59 & 56.05 & \underline{63.79} & 48.67 & 72.88 & \underline{66.67} & 65.80 & \underline{57.25} & 78.76 & \underline{79.17} & 64.73 \\
\hline
\multicolumn{17}{c}{\textbf{Open-Source General-Purpose MLLMs}} \\
\hline
Qwen3.5-122B-A10B (2026) & 66.94 & 55.62 & 64.74 & 64.74 & 48.85 & 46.98 & 40.53 & 62.76 & 50.67 & 57.81 & 53.33 & 54.72 & 49.62 & 73.45 & 70.83 & 57.45 \\
Qwen3.5-35B-A3B (2026) & 65.29 & 50.36 & 65.59 & 60.40 & 46.54 & 47.41 & 40.26 & 61.03 & 52.00 & 57.26 & 53.33 & 59.93 & 46.56 & 73.45 & 75.83 & 56.66 \\
Qwen3.5-9B (2026) & 60.33 & 43.48 & 58.67 & 53.76 & 48.85 & 35.78 & 36.84 & 46.55 & 50.67 & 54.52 & 47.62 & 58.63 & 51.15 & 72.57 & 75.83 & 51.58 \\
\hline
\multicolumn{17}{c}{\textbf{Open-Source Medical MLLMs and Agents}} \\
\hline
LingShu-32B (2025) & 58.68 & 40.04 & 51.90 & 55.20 & 40.55 & 41.38 & 48.95 & 53.10 & 41.33 & 49.59 & 48.57 & 47.23 & 51.91 & 74.34 & 67.50 & 49.73 \\
MedGemma-27B (2025) & 35.12 & 29.89 & 41.33 & 41.62 & 31.80 & 28.02 & 35.00 & 43.45 & 43.33 & 38.63 & 37.14 & 43.65 & 45.80 & 64.60 & 67.50 & 39.28 \\
MedAgent-Pro (2025) & 63.22 & 38.59 & 50.63 & 47.11 & 41.94 & 31.90 & 31.05 & 49.66 & 42.67 & 54.25 & 45.71 & 52.12 & 52.67 & 69.91 & 78.33 & 47.59 \\
MMedAgent (2024) & 35.54 & 32.25 & 28.07 & 35.26 & 17.05 & 22.84 & 31.58 & 34.48 & 22.67 & 26.58 & 32.38 & 31.27 & 45.04 & 21.24 & 25.00 & 29.80 \\
\hline
\multicolumn{17}{c}{\textbf{Open-Source Pathology-Specific MLLMs and Agents}} \\
\hline
Patho-R1-7B (2025) & 72.31 & 55.62 & 63.05 & 60.40 & 41.47 & 54.74 & 53.68 & 53.45 & 50.00 & 56.16 & 56.19 & 47.56 & 54.96 & 68.14 & 45.83 & 56.42 \\
PathGen-LLaVA (2024) & 57.44 & 45.47 & 59.94 & 55.49 & 40.09 & 46.55 & 47.89 & 46.55 & 42.67 & 50.68 & 42.86 & 45.93 & 47.33 & 73.45 & 55.83 & 50.86 \\
Quilt-LLaVA (2023) & 30.58 & 28.08 & 32.86 & 34.39 & 28.57 & 27.59 & 27.89 & 34.48 & 40.67 & 30.68 & 35.24 & 36.16 & 52.67 & 54.87 & 51.67 & 33.51 \\
Patho-AgenticRAG (2025) & 60.33 & 46.92 & 50.21 & 47.11 & 30.41 & 45.26 & 46.05 & 50.69 & 42.67 & 46.58 & 50.48 & 40.72 & 52.67 & 73.45 & 53.33 & 48.02 \\
\hline\hline
\end{tabular}
\caption{Closed-ended accuracy (\%) by pathology task. MR, ETR, MF, TL, MA, DC, ID, DD, HG, BI, AW, RS, IA, TE, and RT denote Modality
Recognition, Entity/Tissue Recognition, Morphologic Finding, Target
Localization, Morphometric Analysis, Diagnostic Classification, Integrated
Diagnosis, Differential Diagnosis, Histological Grading, Biomarker
Interpretation, Ancillary Workup, Risk Stratification, Intraoperative
Assessment, Therapeutic Eligibility, and Reflex Testing, respectively.}
\label{tab:closed_task}
\end{table*}

\begin{table*}[t]
\centering
\small
\renewcommand{\arraystretch}{1.18}
\setlength{\tabcolsep}{0.62mm}
\begin{tabular}{@{}l|*{5}{c}|*{6}{c}|*{4}{c}|c@{}}
\hline\hline
\textbf{Systems} & \multicolumn{5}{c|}{\textbf{Perception}} & \multicolumn{6}{c|}{\textbf{Diagnosis}} & \multicolumn{4}{c|}{\textbf{Clinical Decision Support}} & \textbf{Overall} \\
\cline{2-6}\cline{7-12}\cline{13-16}
 & \textbf{MR} & \textbf{ETR} & \textbf{MF} & \textbf{TL} & \textbf{MA} & \textbf{DC} & \textbf{ID} & \textbf{DD} & \textbf{HG} & \textbf{BI} & \textbf{AW} & \textbf{RS} & \textbf{IA} & \textbf{TE} & \textbf{RT} &  \\
\textit{$N$} & 452 & 615 & 464 & 183 & 145 & 793 & 285 & 138 & 149 & 187 & 149 & 147 & 150 & 149 & 121 & 4,127 \\
\hline
\multicolumn{17}{c}{\textbf{Closed-Source General-Purpose MLLMs}} \\
\hline
Gemini-3.1-Pro (2026) & \underline{49.59} & \textbf{40.52} & 38.06 & 38.83 & 62.66 & \textbf{22.39} & \textbf{35.65} & \textbf{54.86} & \underline{58.93} & \textbf{52.19} & \underline{29.68} & 58.54 & 39.60 & 70.77 & 56.52 & \textbf{41.57} \\
Claude-Opus-4.8 (2026) & 38.07 & 35.11 & \textbf{45.50} & \textbf{44.02} & \textbf{68.55} & 15.93 & \underline{29.75} & \underline{53.89} & \textbf{64.23} & \underline{48.02} & 27.83 & \textbf{77.69} & 54.77 & \textbf{87.15} & \textbf{75.72} & \underline{41.42} \\
GPT-5.5 (2026) & 40.52 & 27.85 & 37.32 & 38.85 & \underline{67.79} & 12.43 & 21.27 & 46.06 & 55.18 & 39.81 & 17.76 & 67.15 & 51.67 & \underline{82.15} & 68.37 & 35.97 \\
\hline
\multicolumn{17}{c}{\textbf{Open-Source General-Purpose MLLMs}} \\
\hline
Qwen3.5-122B-A10B (2026) & 39.04 & 35.03 & 37.88 & \underline{41.58} & 65.83 & 13.03 & 24.16 & 41.06 & 47.42 & 47.83 & 22.72 & \underline{68.98} & 57.88 & 77.11 & \underline{69.86} & 37.55 \\
Qwen3.5-35B-A3B (2026) & 37.65 & 31.69 & 39.59 & 33.99 & 63.41 & 12.81 & 21.28 & 39.18 & 52.32 & 45.48 & 27.06 & 66.15 & 53.84 & 74.56 & 67.45 & 36.18 \\
Qwen3.5-9B (2026) & 30.66 & 24.36 & 28.25 & 31.23 & 59.17 & 7.50 & 15.42 & 32.26 & 44.43 & 38.72 & 19.66 & 52.11 & 56.37 & 65.37 & 48.43 & 28.97 \\
\hline
\multicolumn{17}{c}{\textbf{Open-Source Medical MLLMs and Agents}} \\
\hline
LingShu-32B (2025) & 26.47 & 23.37 & 29.19 & 32.65 & 52.41 & 7.14 & 15.35 & 31.93 & 46.59 & 34.57 & 16.96 & 52.14 & 31.63 & 65.40 & 40.76 & 26.88 \\
MedGemma-27B (2025) & 15.49 & 18.88 & 23.79 & 24.32 & 32.62 & 4.47 & 12.42 & 28.21 & 35.03 & 18.69 & 8.32 & 38.80 & 56.30 & 61.98 & 42.88 & 21.41 \\
MedAgent-Pro (2025) & 32.68 & 26.75 & 36.59 & 33.11 & 55.41 & 9.29 & 19.81 & 42.08 & 47.66 & 32.89 & 22.10 & 65.42 & \textbf{67.88} & 76.38 & 66.05 & 33.16 \\
MMedAgent (2024) & 12.27 & 18.01 & 17.29 & 23.11 & 36.28 & 6.32 & 12.16 & 34.58 & 37.35 & 21.76 & 11.09 & 43.90 & 38.39 & 57.92 & 29.08 & 20.12 \\
\hline
\multicolumn{17}{c}{\textbf{Open-Source Pathology-Specific MLLMs and Agents}} \\
\hline
Patho-R1-7B (2025) & \textbf{55.20} & \underline{35.46} & \underline{43.91} & 41.17 & 44.21 & \underline{19.36} & 25.74 & 44.46 & 57.35 & 41.63 & \textbf{34.63} & 68.27 & \underline{63.16} & 73.66 & 49.39 & 40.67 \\
PathGen-LLaVA (2024) & 30.15 & 27.67 & 32.39 & 31.89 & 31.38 & 13.40 & 15.89 & 24.41 & 50.56 & 32.17 & 17.15 & 54.22 & 47.87 & 64.46 & 30.30 & 28.86 \\
Quilt-LLaVA (2023) & 13.83 & 12.85 & 12.25 & 11.67 & 26.83 & 3.18 & 9.68 & 21.22 & 33.05 & 18.07 & 5.27 & 29.54 & 42.50 & 51.64 & 23.99 & 15.62 \\
Patho-AgenticRAG (2025) & 29.42 & 19.43 & 25.29 & 22.08 & 27.14 & 7.63 & 14.88 & 19.14 & 38.15 & 21.15 & 15.84 & 42.93 & 49.34 & 54.36 & 33.69 & 23.21 \\
\hline\hline
\end{tabular}
\caption{Open-ended WSI-Precision (\%) by pathology task. MR, ETR, MF, TL, MA, DC, ID, DD, HG, BI, AW, RS, IA, TE, and RT denote Modality
Recognition, Entity/Tissue Recognition, Morphologic Finding, Target
Localization, Morphometric Analysis, Diagnostic Classification, Integrated
Diagnosis, Differential Diagnosis, Histological Grading, Biomarker
Interpretation, Ancillary Workup, Risk Stratification, Intraoperative
Assessment, Therapeutic Eligibility, and Reflex Testing, respectively.}
\label{tab:open_task}
\end{table*}

\section{Additional Results and Analyses}
\label{app:additional_results}

\subsection{Pathologist Comparison}
\label{app:pathologist_results}

Two junior pathologists independently answered the same task-stratified
150-question subset, comprising 50 Perception, 60 Diagnosis, and 40 Clinical
Decision Support questions. They receive the same benchmark images and
questions as the evaluated systems, without source captions or construction
evidence. Their mean performance is reported as a descriptive human reference.
Across the subset, the two pathologists achieve a mean combined score of
61.84\%, a closed-ended accuracy of 62.50\% (50/80), and an open-ended
claim-level score of 61.10\%. Tables~\ref{tab:pathologist_by_modality_group_format}
and~\ref{tab:pathologist_by_task_family_format} report format-specific
comparisons aggregated by modality group and task family, respectively.

\begin{table*}[t]
\centering
\small
\setlength{\tabcolsep}{5.5pt}
\renewcommand{\arraystretch}{1.0}
\begin{tabular}{lccccc}
\toprule
\textbf{System / Reader} & \textbf{Gross Morphology} &
\textbf{Microscopic Morphology} & \textbf{Phenotype \& Composition} &
\textbf{Molecular Features} & \textbf{Overall} \\
\midrule
\multicolumn{6}{c}{\textbf{Closed-ended accuracy}} \\
\textit{$N$} & 7 & 41 & 28 & 4 & 80 \\
Gemini-3.1-Pro & 42.86 & 60.98 & 82.14 & 75.00 & 67.50 \\
Claude-Opus-4.8 & 42.86 & 53.66 & 71.43 & 50.00 & 58.75 \\
GPT-5.5 & 42.86 & 58.54 & 78.57 & 50.00 & 63.75 \\
Patho-R1-7B & 42.86 & 53.66 & 64.29 & 25.00 & 55.00 \\
Junior pathologists & 42.86 & 60.98 & 71.43 & 50.00 & 62.50 \\
\midrule
\multicolumn{6}{c}{\textbf{Open-ended claim-level score}} \\
\textit{$N$} & 3 & 29 & 32 & 6 & 70 \\
Gemini-3.1-Pro & 47.78 & 43.10 & 69.38 & 81.67 & 58.62 \\
Claude-Opus-4.8 & 86.67 & 50.00 & 69.84 & 83.33 & 63.50 \\
GPT-5.5 & 54.44 & 43.79 & 76.25 & 56.67 & 60.19 \\
Patho-R1-7B & 31.11 & 38.74 & 71.09 & 61.67 & 55.17 \\
Junior pathologists & 55.56 & 45.17 & 75.63 & 63.33 & 61.10 \\
\midrule
\multicolumn{6}{c}{\textbf{Combined score}} \\
\textit{$N$} & 10 & 70 & 60 & 10 & 150 \\
Gemini-3.1-Pro & 44.33 & 53.57 & 75.33 & 79.00 & 63.36 \\
Claude-Opus-4.8 & 56.00 & 52.14 & 70.58 & 70.00 & 60.97 \\
GPT-5.5 & 46.33 & 52.43 & 77.33 & 54.00 & 62.09 \\
Patho-R1-7B & 39.33 & 47.48 & 67.92 & 47.00 & 55.08 \\
Junior pathologists & 46.67 & 54.43 & 73.67 & 58.00 & 61.84 \\
\bottomrule
\end{tabular}
\caption{Format-specific performance (\%) on the 150-question human-reference
subset, stratified by visual-evidence modality group.}
\label{tab:pathologist_by_modality_group_format}
\end{table*}

\begin{table*}[t]
\begin{minipage}[t]{0.50\textwidth}
\vspace{0pt}
\centering
\small
\setlength{\tabcolsep}{4pt}
\renewcommand{\arraystretch}{1.05}
\begin{tabular}{lrrrr}
\toprule
\textbf{System / Reader} & \textbf{Perc.} & \textbf{Diag.} &
\textbf{CDS} & \textbf{Overall} \\
\midrule
\multicolumn{5}{c}{\textbf{Closed-ended accuracy}} \\
\textit{$N$} & 21 & 45 & 14 & 80 \\
Gemini-3.1-Pro & 71.43 & 66.67 & 64.29 & 67.50 \\
Claude-Opus-4.8 & 47.62 & 62.22 & 64.29 & 58.75 \\
GPT-5.5 & 66.67 & 57.78 & 78.57 & 63.75 \\
Patho-R1-7B & 57.14 & 51.11 & 64.29 & 55.00 \\
Junior pathologists & 42.86 & 71.11 & 64.29 & 62.50 \\
\midrule
\multicolumn{5}{c}{\textbf{Open-ended claim-level score}} \\
\textit{$N$} & 29 & 15 & 26 & 70 \\
Gemini-3.1-Pro & 59.77 & 58.00 & 57.69 & 58.62 \\
Claude-Opus-4.8 & 67.59 & 27.33 & 79.81 & 63.50 \\
GPT-5.5 & 56.67 & 45.33 & 72.69 & 60.19 \\
Patho-R1-7B & 60.80 & 47.33 & 53.40 & 55.17 \\
Junior pathologists & 60.92 & 44.67 & 70.77 & 61.10 \\
\midrule
\multicolumn{5}{c}{\textbf{Combined score}} \\
\textit{$N$} & 50 & 60 & 40 & 150 \\
Gemini-3.1-Pro & 64.67 & 64.50 & 60.00 & 63.36 \\
Claude-Opus-4.8 & 59.20 & 53.50 & 74.38 & 60.97 \\
GPT-5.5 & 60.87 & 54.67 & 74.75 & 62.09 \\
Patho-R1-7B & 59.27 & 50.17 & 57.21 & 55.08 \\
Junior pathologists & 53.33 & 64.50 & 68.50 & 61.84 \\
\bottomrule
\end{tabular}
\caption{Format-specific performance (\%) on the 150-question human-reference
subset, stratified by task family. Perc., Diag., and CDS denote Perception,
Diagnosis, and Clinical Decision Support, respectively.}
\label{tab:pathologist_by_task_family_format}
\end{minipage}\hfill
\begin{minipage}[t]{0.46\textwidth}
\vspace{0pt}
\centering
\small
\setlength{\tabcolsep}{3.1pt}
\renewcommand{\arraystretch}{1.06}
\begin{tabular}{llrrrr}
\toprule
\textbf{Input} & \textbf{System} & \textbf{Perc.} & \textbf{Diag.} &
\textbf{CDS} & \textbf{Overall} \\
\midrule
Image & GPT-5.5 & 66.17 & 61.04 & 68.70 & 64.73 \\
No image & GPT-5.5 & 28.22 & 28.58 & 36.81 & 29.70 \\
Image & Gemini-3.1-Pro & 78.65 & 69.58 & 71.68 & 74.31 \\
No image & Gemini-3.1-Pro & 30.06 & 31.87 & 42.03 & 32.59 \\
Image & Claude-Opus-4.8 & 70.18 & 63.47 & 76.90 & 68.84 \\
No image & Claude-Opus-4.8 & 30.98 & 32.59 & 43.67 & 33.55 \\
\bottomrule
\end{tabular}
\caption{Closed-ended performance (\%) with and without images by task family.
Perc., Diag., and CDS denote Perception, Diagnosis, and Clinical Decision
Support.}
\label{tab:no_image}

\vspace{22pt}
\centering
\small
\setlength{\tabcolsep}{7pt}
\renewcommand{\arraystretch}{1.08}
\begin{tabular}{lrrr}
\toprule
\textbf{Construction method} & \textbf{Valid} & \textbf{Invalid} & \textbf{Valid rate} \\
\midrule
PathVQALoop & 65 & 25 & 72.2\% \\
Single-pass & 34 & 56 & 37.8\% \\
\bottomrule
\end{tabular}
\caption{Human-audited validity in the controlled
PathVQALoop--single-pass comparison.}
\label{tab:construction_validity}
\end{minipage}

\vspace{22pt}
\begin{minipage}[t]{0.50\textwidth}
\vspace{0pt}
\centering
\small
\setlength{\tabcolsep}{6pt}
\renewcommand{\arraystretch}{1.08}
\begin{tabular}{lrr}
\toprule
\textbf{Stage} & \textbf{Reviewer} & \textbf{Pathology expert} \\
\midrule
S1 & 64.6 & 67.7 \\
S2 & 68.1 & 63.1 \\
S3 & 59.8 & 69.2 \\
S4 & 46.2 & 49.2 \\
S5 & 31.3 & 33.1 \\
S6 & 12.5 & 13.8 \\
S7 & 0.0 & 0.0 \\
\bottomrule
\end{tabular}
\caption{Human-review rejection rates (\%) across seven PathVQALoop feedback
stages.}
\label{tab:feedback_round_rejection}
\end{minipage}\hfill
\begin{minipage}[t]{0.46\textwidth}
\vspace{0pt}
\centering
\small
\setlength{\tabcolsep}{4pt}
\begin{tabular}{lrrr}
\toprule
\textbf{Component} & \textbf{Mean input} & \textbf{Mean output} & \textbf{Mean total} \\
\midrule
Generation & 1,245.4 & 221.2 & 1,466.6 \\
Auditing & 4,250.4 & 429.6 & 4,680.0 \\
Full workflow & 5,495.8 & 650.8 & 6,146.6 \\
\bottomrule
\end{tabular}
\caption{Model-token consumption in the sampled PathVQALoop run.}
\label{tab:pathvqaloop_tokens}
\end{minipage}
\end{table*}

\subsection{Image-Dependence Ablation}
\label{app:no_image_ablation}

The three proprietary MLLMs are evaluated on the closed-ended subset with and
without images. The question text, answer choices, prompts, default inference
settings, response parsing, and retry policy are identical across conditions;
only the image input is omitted. Table~\ref{tab:no_image} reports the
corresponding results by task family and overall.

Removing images decreases overall accuracy by 41.72, 35.29, and 35.03
percentage points for Gemini-3.1-Pro, Claude-Opus-4.8, and GPT-5.5,
respectively. This result supports substantial aggregate image dependence for
the three tested systems on the closed-ended subset.

\subsection{PathVQALoop Validation}
\label{app:construction_analysis}

\paragraph{Controlled construction comparison.} In an initial automated comparison, PathVQALoop and a single-pass baseline used the same 90 task-stratified targets (six per task) and fixed image--text pairs. Each method generated one candidate per target without human feedback. Two junior pathologists independently assessed the candidates, with disagreements adjudicated by a senior pathologist. The audit identified 65 valid PathVQALoop candidates (72.2\%) and 34 valid single-pass candidates (37.8\%; Table~\ref{tab:construction_validity}).

\paragraph{Feedback-round analysis.}
Table~\ref{tab:feedback_round_rejection} compares human-review rejection rates
across seven chronological construction stages. Each stage aggregates four
consecutive reviewer checkpoints and is aligned with one pathology-expert
checkpoint.

\paragraph{Construction cost.}
We estimate model-token consumption for a five-candidate Diagnostic
Classification run. Per-question averages are summarized in
Table~\ref{tab:pathvqaloop_tokens}.

Auditing consumes an average of 4,680.0 tokens per question, bringing the full
workflow to 6,146.6 tokens per question, or 4.19 times the cost of generation
alone.

\end{document}